\documentclass[10pt,letterpaper]{article}

\usepackage[T1]{fontenc}
\usepackage[letterpaper,textwidth=6.35in,textheight=9.05in,centering,headheight=14pt]{geometry}
\usepackage{microtype}
\usepackage{amsmath}
\DeclareFontShape{OT1}{cmr}{m}{n}{<-8>cmr7 <8-10>cmr9 <10->cmr10}{}
\DeclareFontShape{OML}{cmm}{m}{it}{<-8>cmmi7 <8-10>cmmi10 <10->cmmi10}{}
\DeclareFontShape{OMS}{cmsy}{m}{n}{<-8>cmsy7 <8-10>cmsy9 <10->cmsy10}{}
\DeclareFontShape{OMX}{cmex}{m}{n}{<->cmex10}{}
\DeclareFontFamily{T1}{lmtt}{\hyphenchar\font=-1\relax}
\DeclareFontShape{T1}{lmtt}{m}{n}{<-10>ec-lmtt9 <10->ec-lmtt10}{}
\SetMathAlphabet{\mathbf}{normal}{T1}{ptm}{b}{n}
\SetMathAlphabet{\mathsf}{normal}{T1}{lmtt}{m}{n}
\usepackage{graphicx}
\usepackage{booktabs,array,longtable}
\usepackage{enumitem}
\usepackage{fancyhdr}
\usepackage[numbers,sort&compress]{natbib}
\usepackage{xcolor}
\usepackage{hyperref}
\makeatletter
\g@addto@macro\UrlBreaks{\do\_\do\<\do\>}
\newenvironment{appendixtable}{%
  \par\medskip\noindent\begin{minipage}{\linewidth}\centering\small
  \def\@captype{table}%
}{\end{minipage}\par\medskip}
\makeatother

\definecolor{inkblue}{HTML}{154B61}
\newcommand{\AuthorTwo}{Wei Xiong}
\newcommand{\ReportTitle}{LongRua-Mech: Agency Above, Accountability Below for Compositional Robot-Use Agents}
\hypersetup{colorlinks,linkcolor=inkblue,citecolor=inkblue,urlcolor=inkblue,
  pdftitle={\ReportTitle},pdfauthor={Dongping Liu, \AuthorTwo, Chao Hua, Fei Huang}}
\setlist{nosep,leftmargin=*}
\renewcommand{\arraystretch}{1.14}

\counterwithin{equation}{section}
\newtheorem{proposition}{Proposition}[section]

\newcolumntype{L}[1]{>{\raggedright\arraybackslash}p{#1}}
\newcommand{\code}[1]{\nolinkurl{#1}}
\newcommand{\cname}[1]{\texttt{#1}}

\newcommand{\Sum}{\mathop{\mathchoice{\scalebox{1.30}{\ensuremath{\Sigma}}}{\Sigma}{\Sigma}{\Sigma}}\displaylimits}

\title{\sffamily\bfseries\ReportTitle}
\author{Dongping Liu \qquad \AuthorTwo\textsuperscript{\normalfont\dag} \qquad
  Chao Hua\textsuperscript{\normalfont\dag} \qquad
  Fei Huang\thanks{First corresponding author. \textsuperscript{\normalfont\dag}Co-second corresponding authors.}\\[4pt]
  Longshine AI Research, China\\[2pt]
  {\small\href{mailto:liudongping@longshine.com}{\texttt{liudongping@longshine.com}},\enspace \href{mailto:xiongwei@longshine.com}{\texttt{xiongwei@longshine.com}}}\\[-1pt]
  {\small\href{mailto:huachao@longshine.com}{\texttt{huachao@longshine.com}},\enspace \href{mailto:huangfei@longshine.com}{\texttt{huangfei@longshine.com}}}}
\date{December 18, 2026}

\newcommand{\TripleN}{1696}
\newcommand{\TripleMissN}{345}
\newcommand{\TripleMissSolved}{202}

\newcommand{\TriplePassN}{938}

\newcommand{\TriplePassFailed}{30}
\newcommand{\SharedControlN}{239}
\newcommand{\SharedAstra}{212}
\newcommand{\SharedHighFull}{164}
\newcommand{\SharedHigh}{166}
\newcommand{\WristMaxError}{0.165}

\newcommand{\RoboThreshold}{0.6}
\newcommand{\RoboBlocked}{2.5}

\newcommand{\PrimarySR}{88.27}
\newcommand{\PrimaryScore}{90.43}
\newcommand{\FinishConflict}{98}

\newcommand{\FinishPassClosed}{1471}
\newcommand{\ConflictDelta}{$-0.94$}
\newcommand{\ConflictCI}{$[-4.30, 3.24]$}
\newcommand{\ConflictA}{98}

\newcommand{\ConflictH}{114}

\newcommand{\OtherFailureDelta}{$-19.96$}
\newcommand{\OtherFailureCI}{$[-26.90, -13.61]$}
\newcommand{\OtherFailureA}{119}

\newcommand{\OtherFailureH}{458}

\newcommand{\ConflictBoth}{25}
\newcommand{\FinishTransitionTable}{\begin{tabular*}{\linewidth}{@{\extracolsep{\fill}}lrrrr@{}}
\toprule
Sol high / Astra high & Solved & Failure with claim & Other failure & Total \\
\midrule
Solved & 1071 & 30 & 25 & 1126 \\
Failure with claim & 76 & 25 & 13 & 114 \\
Other failure & 334 & 43 & 81 & 458 \\
Total & 1481 & 98 & 119 & 1698 \\
\bottomrule
\end{tabular*}}
\newcommand{\MusicConflict}{26}
\newcommand{\MusicFailures}{26}

\newcommand{\KeyConflict}{1}
\newcommand{\KeyFailures}{39}

\newcommand{\FinishTable}{\begin{tabular*}{\linewidth}{@{\extracolsep{\fill}}lrrrrrrrr@{}}
\toprule
Run & Failed & Unlinked & Claims & \% failed & 50/5 & 100/10 & 200/20 & Pass closed \\
\midrule
Astra high & 218 & 0 & 98 & 45.0 & 88 & 80 & 60 & 1471 \\
Sol high full & 573 & 0 & 115 & 20.1 & 95 & 84 & 59 & 1115 \\
Sol xhigh full & 534 & 1 & 122 & 22.8 & 104 & 88 & 61 & 1154 \\
\bottomrule
\end{tabular*}}
\newcommand{\FreezeExpOneTable}{\begin{tabular*}{\linewidth}{@{\extracolsep{\fill}}lrrrrrrrr@{}}
\toprule
Dimension & Ledgers & $N$ & A SR & A Score & H SR & H Score & X SR & X Score \\
\midrule
Generalization & 24 & 600 & 84.17 & 87.89 & 57.00 & 62.37 & 60.83 & 65.93 \\
Precision & 8 & 400 & 80.25 & 82.41 & 60.75 & 65.55 & 60.25 & 64.94 \\
Long-Horizon & 8 & 400 & 90.00 & 92.59 & 66.00 & 77.01 & 67.25 & 76.83 \\
Memory & 6 & 300 & 98.67 & 98.83 & 92.67 & 92.83 & 97.00 & 97.00 \\
Equal dimensions & 46 & 1700 & 88.27 & 90.43 & 69.10 & 74.44 & 71.33 & 76.17 \\
Episode pool & 46 & 1700 & 87.18 & 89.64 & 66.29 & 71.94 & 68.59 & 73.74 \\
\bottomrule
\end{tabular*}}
\newcommand{\ObsXSR}{68.59}

\newcommand{\ObsXInvoked}{405}
\newcommand{\ObsXAccepted}{3}

\newcommand{\ObsHSR}{66.29}

\newcommand{\ObsHInvoked}{283}
\newcommand{\ObsHAccepted}{1}

\newcommand{\ObsHighSolved}{167}

\newcommand{\ObsMandatorySolved}{105}

\newcommand{\ObsAstraSR}{87.18}
\newcommand{\ObsAstraSolved}{1482}

\newcommand{\ResultXSR}{71.33}

\newcommand{\ResultHSR}{69.10}

\newcommand{\PairRouteDelta}{$+25.83$}
\newcommand{\PairRouteCI}{$[16.36, 34.40]$}

\newcommand{\PairRouteHolm}{$1.59\times 10^{-9}$}

\newcommand{\PairComposedDelta}{$+10.88$}

\newcommand{\PairBareDelta}{$+30.54$}

\newcommand{\PairAstraPairs}{1,698}
\newcommand{\PairAstraWins}{410}
\newcommand{\PairAstraLosses}{55}
\newcommand{\PairAstraDelta}{$+20.91$}
\newcommand{\PairAstraCI}{$[14.07, 28.09]$}

\newcommand{\PairBundleDelta}{$+12.50$}

\newcommand{\PairRepeatDelta}{$+0.83$}
\newcommand{\PairRepeatCI}{$[-5.19, 7.50]$}

\newcommand{\TailFailures}{218}
\newcommand{\TailPartial}{163}

\newcommand{\TailMiss}{129}
\newcommand{\TailUnverified}{41}
\newcommand{\TailFinished}{202}
\newcommand{\TailClosed}{16}

\newcommand{\VideoCount}{23,910}
\newcommand{\CaptureDate}{2026-12-15}
\newcommand{\CaptureTime}{03:10:35}

\newcommand{\XTasks}{34}
\newcommand{\HighTasks}{20}
\newcommand{\FreezePairedTable}{\begin{tabular*}{\linewidth}{@{\extracolsep{\fill}}lrrrrrrr@{}}
\toprule
Candidate $-$ reference & Pairs & W/L & $\Delta$ SR & 95\% interval & $\Delta$ Score & Exact $p$ & Holm \\
\midrule
Sol high full $-$ Sol xhigh full & 1698 & 187/226 & -2.30 & $[-5.07, 0.24]$ & -1.81 & 0.0614 & 0.4296 \\
High $-$ Xhigh slice & 240 & 41/32 & 3.75 & $[-0.42, 8.33]$ & 2.69 & 0.3492 & 1.0000 \\
High $-$ Medium & 240 & 46/25 & 8.75 & $[2.38, 15.20]$ & 7.69 & 0.0170 & 0.1360 \\
High $-$ Basic stepwise & 239 & 95/22 & 30.54 & $[16.44, 45.56]$ & 28.72 & $5.31\times 10^{-12}$ & $9.03\times 10^{-11}$ \\
High $-$ Basic composed & 239 & 50/24 & 10.88 & $[4.37, 17.34]$ & 8.01 & 0.0034 & 0.0371 \\
High $-$ Mandatory & 240 & 79/17 & 25.83 & $[16.36, 34.40]$ & 24.19 & $9.94\times 10^{-11}$ & $1.59\times 10^{-9}$ \\
High $-$ Strict & 240 & 71/20 & 21.25 & $[14.58, 29.09]$ & 19.58 & $7.25\times 10^{-8}$ & $1.09\times 10^{-6}$ \\
Selective $-$ Strict & 239 & 50/20 & 12.55 & $[6.43, 19.28]$ & 13.16 & $4.40\times 10^{-4}$ & 0.0057 \\
Selective $-$ Advisory & 239 & 28/44 & -6.69 & $[-16.32, 3.07]$ & -4.35 & 0.0764 & 0.4582 \\
High $-$ Advisory & 239 & 41/37 & 1.67 & $[-4.84, 9.22]$ & 1.74 & 0.7343 & 1.0000 \\
High $-$ Selective & 239 & 43/22 & 8.79 & $[1.67, 16.51]$ & 6.51 & 0.0125 & 0.1125 \\
Advisory $-$ Strict & 239 & 67/20 & 19.67 & $[11.40, 27.78]$ & 17.93 & $4.31\times 10^{-7}$ & $6.03\times 10^{-6}$ \\
Advisory $-$ No servo & 239 & 55/29 & 10.88 & $[1.91, 18.92]$ & 11.17 & 0.0060 & 0.0604 \\
High $-$ No servo & 240 & 54/24 & 12.50 & $[5.45, 20.00]$ & 12.85 & $9.01\times 10^{-4}$ & 0.0108 \\
Flash high $-$ Flash clean & 240 & 7/9 & -0.83 & $[-3.18, 0.87]$ & -0.73 & 0.8036 & 1.0000 \\
Flash high $-$ Flash strict$^*$ & 230 & 12/6 & 2.61 & $[-1.67, 7.73]$ & 4.00 & 0.2379 & 0.9515 \\
Flash strict $-$ Flash clean$^*$ & 230 & 7/15 & -3.48 & $[-9.52, 1.30]$ & -4.85 & 0.1338 & 0.6690 \\
Astra high $-$ Sol high full & 1698 & 410/55 & 20.91 & $[14.07, 28.09]$ & 17.72 & $3.52\times 10^{-68}$ & $6.33\times 10^{-67}$ \\
\bottomrule
\end{tabular*}}
\newcommand{\FreezeStrataTable}{\begin{tabular*}{\linewidth}{@{\extracolsep{\fill}}lrrrrrr@{}}
\toprule
Common layouts & Ledgers & Pairs & A solved & H solved & $\Delta$ SR & 95\% interval \\
\midrule
All closed & 46 & 1698 & 1481 & 1126 & 20.91 & $[14.07, 28.09]$ \\
Ablation subset & 24 & 239 & 212 & 164 & 20.08 & $[11.15, 29.72]$ \\
Generalization & 24 & 600 & 505 & 342 & 27.17 & $[16.67, 38.00]$ \\
Long-Horizon & 8 & 399 & 360 & 264 & 24.06 & $[8.52, 42.11]$ \\
Memory & 6 & 299 & 295 & 277 & 6.02 & $[0.00, 13.47]$ \\
Precision & 8 & 400 & 321 & 243 & 19.50 & $[4.50, 33.75]$ \\
\bottomrule
\end{tabular*}}
\newcommand{\FreezeGuardAnatomyTable}{\begin{tabular*}{\linewidth}{@{\extracolsep{\fill}}lrrrrrrrrrr@{}}
\toprule
Policy & Linked & Checks & Open & Blind & Episodes & R open & R veto & U veto & At open & Before \\
\midrule
High & 240 & -- & -- & -- & -- & -- & -- & -- & -- & -- \\
Advisory & 240 & 1101 & 1101 & 715 & 141 & 329 & 0 & 0 & 0 & 0 \\
Selective & 240 & 1160 & 923 & 554 & 135 & 0 & 287 & 0 & 237 & 50 \\
Strict & 240 & 1653 & 665 & 0 & 0 & 0 & 576 & 609 & 988 & 197 \\
Flash strict & 229 & 705 & 233 & 0 & 0 & 0 & 228 & 318 & 472 & 74 \\
\bottomrule
\end{tabular*}}
\newcommand{\FreezeInventory}{\begin{tabular*}{\linewidth}{@{\extracolsep{\fill}}lrrrrrrrr@{}}
\toprule
Policy & Jobs & Written & Closed & Solved & SR & 95\% interval & Score & 95\% interval \\
\midrule
Astra high & 46/46 & 1700 & 1700/1700 & 1482 & 87.18 & $[78.82, 94.00]$ & 89.64 & $[82.63, 95.30]$ \\
Sol high full & 46/46 & 1700 & 1700/1700 & 1127 & 66.29 & $[55.82, 76.12]$ & 71.94 & $[63.03, 80.14]$ \\
Sol xhigh full & 46/46 & 1700 & 1700/1700 & 1166 & 68.59 & $[57.94, 78.24]$ & 73.74 & $[64.53, 82.12]$ \\
High & 24/24 & 240 & 240/240 & 167 & 69.58 & $[57.20, 82.27]$ & 76.21 & $[65.95, 86.52]$ \\
Medium & 24/24 & 240 & 240/240 & 146 & 60.83 & $[48.15, 73.60]$ & 68.52 & $[58.02, 79.12]$ \\
Basic stepwise & 24/24 & 240 & 240/240 & 93 & 38.75 & $[24.62, 54.09]$ & 47.19 & $[33.65, 61.36]$ \\
Basic composed & 24/24 & 240 & 240/240 & 141 & 58.75 & $[44.78, 73.64]$ & 68.23 & $[56.79, 80.02]$ \\
Mandatory & 24/24 & 240 & 240/240 & 105 & 43.75 & $[29.31, 58.18]$ & 52.02 & $[39.83, 64.43]$ \\
Strict & 24/24 & 240 & 240/240 & 116 & 48.33 & $[34.58, 62.50]$ & 56.62 & $[45.29, 68.41]$ \\
Selective & 24/24 & 240 & 240/240 & 146 & 60.83 & $[44.81, 76.67]$ & 69.73 & $[57.36, 81.70]$ \\
Advisory & 24/24 & 240 & 240/240 & 163 & 67.92 & $[57.31, 78.18]$ & 74.48 & $[65.83, 82.48]$ \\
No servo & 24/24 & 240 & 240/240 & 137 & 57.08 & $[44.62, 70.00]$ & 63.35 & $[52.37, 74.72]$ \\
Flash high & 24/24 & 240 & 240/240 & 22 & 9.17 & $[2.08, 18.70]$ & 14.73 & $[6.80, 25.00]$ \\
Flash clean & 24/24 & 240 & 240/240 & 24 & 10.00 & $[2.69, 19.58]$ & 15.46 & $[7.35, 25.98]$ \\
Flash strict & 23/24 & 236 & 230/240 & 16 & 6.96 & $[1.43, 15.24]$ & 11.04 & $[4.84, 20.08]$ \\
Xhigh slice & 24/24 & 240 & 240/240 & 158 & 65.83 & $[54.78, 76.92]$ & 73.52 & $[64.63, 82.25]$ \\
\bottomrule
\end{tabular*}}
\newcommand{\FreezeParetoTable}{\begin{tabular*}{\linewidth}{@{\extracolsep{\fill}}lrrrrrrrrr@{}}
\toprule
Policy & Usage & Full & In (M) & Cache \% & Out & Reason & USD & Steps & Seconds \\
\midrule
Astra high & 1700 & 200 & 2.07 & 96.8 & 6583 & 1602 & -- & 520 & 698 \\
Sol high full & 1700 & 484 & 2.91 & 87.3 & 12242 & 6258 & 1.118 & 578 & 783 \\
Sol xhigh full & 1699 & 473 & 3.08 & 87.7 & 14182 & 7698 & 1.167 & 571 & 790 \\
High & 240 & 62 & 2.85 & 87.0 & 11906 & 5956 & 1.107 & 588 & 724 \\
Medium & 240 & 82 & 2.54 & 86.3 & 8199 & 3345 & 0.996 & 606 & 640 \\
Basic stepwise & 240 & 136 & 3.49 & 84.5 & 9838 & 4838 & 1.472 & 399 & 744 \\
Basic composed & 240 & 64 & 1.76 & 85.4 & 10179 & 5278 & 0.767 & 611 & 905 \\
Mandatory & 240 & 79 & 4.32 & 87.8 & 21671 & 12298 & 1.653 & 610 & 1364 \\
Strict & 240 & 86 & 4.67 & 89.1 & 16040 & 8330 & 1.597 & 629 & 1149 \\
Selective & 240 & 75 & 3.45 & 88.0 & 14080 & 7228 & 1.270 & 611 & 904 \\
Advisory & 240 & 63 & 3.15 & 87.6 & 12342 & 6170 & 1.180 & 593 & 851 \\
No servo & 240 & 71 & 3.22 & 86.2 & 15350 & 8239 & 1.323 & 542 & 1103 \\
Flash high & 240 & 0 & 2.73 & 95.6 & 207335 & 184691 & 0.111 & 499 & 1632 \\
Flash clean & 239 & 0 & 2.34 & 94.7 & 207625 & 185134 & 0.107 & 489 & 1656 \\
Flash strict & 229 & 0 & 2.92 & 96.0 & 190884 & 167454 & 0.109 & 442 & 1577 \\
Xhigh slice & 240 & 67 & 3.19 & 87.9 & 14927 & 8108 & 1.204 & 603 & 803 \\
\bottomrule
\end{tabular*}}
\newcommand{\CleanroomGuardTable}{\begin{tabular*}{\linewidth}{@{\extracolsep{\fill}}lrrr@{}}
\toprule
Rule & Valid admitted & Valid blocked & Blind blocked \\
\midrule
Advisory only & 200 & 0 & 0 \\
Legacy planar host & 50 & 150 & 200 \\
Self declared permissive & 200 & 0 & 56 \\
Self declared misclassified & 160 & 40 & 65 \\
Host typed guard & 200 & 0 & 200 \\
\bottomrule
\end{tabular*}}
\newcommand{\CleanroomKleeneTable}{\begin{tabular*}{\linewidth}{@{\extracolsep{\fill}}lrrrr@{}}
\toprule
Rule & Violation masked & Blind admitted & Gap flagged & Valid passed \\
\midrule
Optimistic boolean & 0 & 200 & 0 & 200 \\
Pessimistic boolean & 0 & 0 & 0 & 200 \\
Weak Kleene & 200 & 0 & 200 & 200 \\
Strong Kleene & 0 & 0 & 200 & 200 \\
\bottomrule
\end{tabular*}}
\newcommand{\OfflineTailTable}{\begin{tabular*}{\linewidth}{@{\extracolsep{\fill}}lrrrrrrr@{}}
\toprule
Ledger & Solved & Partial & Linked F & Miss & Carry & Finish & Close \\
\midrule
store laptop and headphones & 2/25 & 20 & 23 & 22 & 3 & 23 & 0 \\
store laptop and headphones (R) & 2/25 & 21 & 23 & 23 & 7 & 23 & 0 \\
insert key & 11/50 & 39 & 39 & 11 & 2 & 34 & 5 \\
fill egg holder & 22/50 & 26 & 28 & 25 & 2 & 28 & 0 \\
play Xylophone & 24/50 & 0 & 26 & 1 & 0 & 26 & 0 \\
hang mugs (R) & 15/25 & 10 & 10 & 2 & 0 & 10 & 0 \\
make toast & 18/25 & 7 & 7 & 7 & 2 & 7 & 0 \\
pack objects into box (R) & 19/25 & 6 & 6 & 6 & 4 & 6 & 0 \\
hang mugs & 20/25 & 5 & 5 & 0 & 0 & 5 & 0 \\
make toast (R) & 20/25 & 4 & 5 & 5 & 4 & 5 & 0 \\
\bottomrule
\end{tabular*}}
\newcommand{\FreezeLedgerTables}{\begin{tabular*}{\linewidth}{@{\extracolsep{\fill}}llrrrrrrr@{}}
\toprule
Dimension & Task & $N$ & A solved & A Score & H solved & H Score & X solved & X Score \\
\midrule
Generalization & arrange largest number & 25 & 25 & 100.00 & 25 & 100.00 & 25 & 100.00 \\
Generalization & arrange largest number (R) & 25 & 23 & 93.20 & 20 & 83.60 & 20 & 82.20 \\
Generalization & fold clothes & 25 & 23 & 93.60 & 15 & 67.20 & 19 & 80.80 \\
Generalization & fold clothes (R) & 25 & 23 & 93.60 & 17 & 72.00 & 12 & 53.60 \\
Generalization & hang mugs & 25 & 20 & 88.00 & 15 & 68.20 & 14 & 68.60 \\
Generalization & hang mugs (R) & 25 & 15 & 74.00 & 9 & 53.20 & 10 & 56.00 \\
Generalization & make toast & 25 & 18 & 86.00 & 7 & 37.00 & 10 & 51.00 \\
Generalization & make toast (R) & 25 & 20 & 88.00 & 4 & 32.00 & 6 & 36.00 \\
Generalization & pack objects into box & 25 & 22 & 90.00 & 13 & 62.00 & 11 & 59.40 \\
Generalization & pack objects into box (R) & 25 & 19 & 82.20 & 5 & 41.00 & 7 & 42.20 \\
Generalization & pour liquid into cup & 25 & 22 & 88.00 & 6 & 24.00 & 6 & 24.00 \\
Generalization & pour liquid into cup (R) & 25 & 23 & 92.00 & 10 & 40.00 & 11 & 44.00 \\
Generalization & push T & 25 & 25 & 100.00 & 23 & 92.00 & 24 & 96.00 \\
Generalization & push T (R) & 25 & 25 & 100.00 & 22 & 88.00 & 24 & 96.00 \\
Generalization & sort nesting dolls by size & 25 & 25 & 100.00 & 16 & 64.00 & 20 & 80.00 \\
Generalization & sort nesting dolls by size (R) & 25 & 25 & 100.00 & 21 & 84.00 & 17 & 68.00 \\
Generalization & stack blocks & 25 & 25 & 100.00 & 25 & 100.00 & 25 & 100.00 \\
Generalization & stack blocks (R) & 25 & 25 & 100.00 & 25 & 100.00 & 24 & 96.00 \\
Generalization & stack bowls & 25 & 25 & 100.00 & 17 & 71.60 & 24 & 96.60 \\
Generalization & stack bowls (R) & 25 & 25 & 100.00 & 21 & 85.80 & 24 & 96.00 \\
Generalization & store laptop and headphones & 25 & 2 & 24.00 & 1 & 18.40 & 0 & 14.40 \\
Generalization & store laptop and headphones (R) & 25 & 2 & 24.80 & 0 & 12.80 & 0 & 13.60 \\
Generalization & sweep blocks & 25 & 25 & 100.00 & 14 & 56.00 & 17 & 68.00 \\
Generalization & sweep blocks (R) & 25 & 23 & 92.00 & 11 & 44.00 & 15 & 60.00 \\
Precision & build tower & 50 & 47 & 94.60 & 20 & 48.80 & 24 & 54.00 \\
Precision & deposit coin & 50 & 41 & 85.20 & 27 & 58.80 & 25 & 57.60 \\
Precision & fasten screws & 50 & 49 & 99.00 & 45 & 95.00 & 47 & 96.40 \\
Precision & insert key & 50 & 11 & 33.70 & 0 & 15.00 & 1 & 16.70 \\
Precision & insert tubes & 50 & 49 & 98.80 & 44 & 92.80 & 41 & 88.80 \\
Precision & play Xylophone & 50 & 24 & 48.00 & 35 & 70.00 & 32 & 64.00 \\
Precision & plug in charger & 50 & 50 & 100.00 & 31 & 62.00 & 28 & 56.00 \\
Precision & pour balls into vase & 50 & 50 & 100.00 & 41 & 82.00 & 43 & 86.00 \\
Long-Horizon & classify objects & 50 & 50 & 100.00 & 50 & 100.00 & 50 & 100.00 \\
Long-Horizon & fill egg holder & 50 & 22 & 60.00 & 6 & 30.20 & 2 & 21.40 \\
Long-Horizon & fill pen holder & 50 & 49 & 98.80 & 20 & 60.70 & 25 & 68.90 \\
Long-Horizon & make kong & 50 & 42 & 84.00 & 28 & 56.00 & 23 & 46.00 \\
Long-Horizon & organize table & 50 & 49 & 99.50 & 17 & 76.00 & 29 & 88.50 \\
Long-Horizon & play stacking toy & 50 & 48 & 98.40 & 47 & 96.40 & 45 & 94.20 \\
Long-Horizon & play tic tac toe & 50 & 50 & 100.00 & 47 & 98.00 & 47 & 98.00 \\
Long-Horizon & put bottles into dustbin & 50 & 50 & 100.00 & 49 & 98.80 & 48 & 97.60 \\
Memory & cover blocks & 50 & 50 & 100.00 & 50 & 100.00 & 50 & 100.00 \\
Memory & imitate sorting sequence & 50 & 49 & 99.00 & 49 & 99.00 & 50 & 100.00 \\
Memory & match and pick from conveyor & 50 & 50 & 100.00 & 43 & 86.00 & 47 & 94.00 \\
Memory & press by number & 50 & 47 & 94.00 & 36 & 72.00 & 46 & 92.00 \\
Memory & swap T & 50 & 50 & 100.00 & 50 & 100.00 & 50 & 100.00 \\
Memory & swap blocks & 50 & 50 & 100.00 & 50 & 100.00 & 48 & 96.00 \\
\bottomrule
\end{tabular*}}
\newcommand{\ReferenceProtocols}{\begin{tabular*}{\linewidth}{@{\extracolsep{\fill}}lrrrr@{}}
\toprule
External study & Episodes & SR & Score & USD/ep \\
\midrule
JustRUA \citep[Table~1]{wang2026justrua} & 111 & 43.3 & 50.3 & 12.53$^*$ \\
Auriga \citep[Table~4]{wang2026auriga} & 6300 & 57.74 & 64.00 & -- \\
\bottomrule
\end{tabular*}}

\newcommand{\PThreeClosedLedgers}{425}
\newcommand{\PThreeRegisteredLedgers}{426}
\newcommand{\PThreeClosedEps}{7,970}
\newcommand{\PThreeFrozenWritten}{7,976}
\newcommand{\PThreePlanCWritten}{2,640}
\newcommand{\PThreePlanCDone}{2,620}
\newcommand{\PThreePrimaryTotal}{10,610}
\newcommand{\PThreeAllWrittenTotal}{10,616}
\newcommand{\PThreeClosedDoneTotal}{10,590}

\newcommand{\PThreeJointTotal}{1,920}
\newcommand{\PThreeJointEnabled}{1,440}
\newcommand{\PThreeJointGuardsOff}{480}
\newcommand{\PThreeJointChecked}{981}
\newcommand{\PThreeJointApplied}{938}

\newcommand{\PThreeShareSolPaired}{19.9}
\newcommand{\PThreeShareAstPaired}{45.2}
\newcommand{\PThreeShareShiftCI}{$[+5.05, +44.65]$}
\newcommand{\PThreeShareSolMarg}{20.1}
\newcommand{\PThreeShareAstMarg}{45.0}
\newcommand{\PThreeNaivePrecNum}{11}
\newcommand{\PThreeNaivePrecDen}{109}
\newcommand{\PThreeNaivePrecPct}{10.1}
\newcommand{\PThreeObsFalseSharePct}{89.9}
\newcommand{\PThreeFixedYPrecBounds}{8.80\%--93.80\%}
\newcommand{\PThreeBudgetStart}{80}
\newcommand{\PThreeBudgetAfter}{79}
\newcommand{\PThreeTriggerPassStart}{10}
\newcommand{\PThreeTriggerAllStart}{90}
\newcommand{\PThreeTriggerAllPost}{89}
\newcommand{\PThreePlanCOuterMLow}{51}
\newcommand{\PThreePlanCOuterMHigh}{319}
\newcommand{\PThreePlanCOuterMLowPct}{1.93}
\newcommand{\PThreePlanCOuterMHighPct}{12.08}
\newcommand{\PThreeJointBothWin}{7}
\newcommand{\PThreeStratExpWW}{7.90}
\newcommand{\PThreeStratLeftP}{0.425}

\newcommand{\PThreeSolWinsZeroBlind}{24}
\newcommand{\PThreeSolWinsZBZeroChk}{21}

\newcommand{\PThreeAstWinsZeroBlind}{10}
\newcommand{\PThreeAstWinsZBZeroChk}{9}
\newcommand{\PThreeStrictAllPassM}{7}
\newcommand{\PThreeStrictAllPassChk}{93}
\newcommand{\PThreeStrictAllPassApp}{39}
\newcommand{\PThreeStrictAllPassRV}{27}
\newcommand{\PThreeStrictAllPassPV}{27}
\newcommand{\PThreePivAstStaticSites}{236}
\newcommand{\PThreePivAstExecCalls}{268}
\newcommand{\PThreePivAstN}{158}
\newcommand{\PThreePivAstRej}{135}
\newcommand{\PThreePivAstCondLo}{81.48}
\newcommand{\PThreePivAstCondHi}{98.52}
\newcommand{\PThreePivAstZeroSteps}{65}
\newcommand{\PThreePivAstSR}{84.18}
\newcommand{\PThreePivAstBefore}{1.42}
\newcommand{\PThreePivAstAfter}{42.35}
\newcommand{\PThreeSolXSliceAbl}{$-3.75$}
\newcommand{\PThreeSolXSliceAblCI}{$[-8.33, +0.42]$}
\newcommand{\PThreeSolXSliceFull}{$-2.92$}
\newcommand{\PThreeSolXSliceFullCI}{$[-8.80, +2.27]$}
\newcommand{\PThreeSolXFull}{$+2.30$}
\newcommand{\PThreeSolXFullCI}{$[-0.24, +5.07]$}
\newcommand{\PThreeDoneRoute}{$-25.00$}
\newcommand{\PThreeDoneRouteCI}{$[-32.11, -17.62]$}
\newcommand{\PThreeDoneGate}{$-1.36$}
\newcommand{\PThreeDoneGateCI}{$[-13.33, +10.00]$}
\newcommand{\PThreeDoneServo}{$-14.09$}
\newcommand{\PThreeDoneServoCI}{$[-22.73, -5.71]$}
\newcommand{\PThreeDoneXhigh}{$+9.09$}
\newcommand{\PThreeDoneXhighCI}{$[+5.00, +13.81]$}
\newcommand{\PThreeDFifteenMin}{$-27.73$}
\newcommand{\PThreeDFifteenMax}{$-20.59$}
\newcommand{\PThreeDStressHolm}{0.0691}
\newcommand{\PThreeDStressSixtySixHolm}{0.2316}
\newcommand{\PThreeAstRouteFRR}{0.921}
\newcommand{\PThreeAstRouteFRRCI}{$[0.657, 1.184]$}
\newcommand{\PThreeRTwoWritten}{289}
\newcommand{\PThreeRTwoClosed}{283}
\newcommand{\PThreeRTwoAstPrior}{168}
\newcommand{\PThreeRTwoAstActive}{179}
\newcommand{\PThreeRTwoAstBoth}{149}
\newcommand{\PThreeRTwoFirstAnyCI}{$[13.06, 27.00]$}
\newcommand{\PThreeAttemptsTotal}{7,208}
\newcommand{\PThreeAttemptsFrozen}{6,618}
\newcommand{\PThreeAttemptsJournalFrozen}{6,165}
\newcommand{\PThreeAttemptsJournalPlanC}{453}
\newcommand{\PThreeAttemptsPlanC}{590}
\newcommand{\PThreePlanCDispatchStarts}{302}
\newcommand{\PThreePlanCDispatchEnds}{288}
\newcommand{\PThreePlanCJournalQuarantines}{12}
\newcommand{\PThreePlanCQuarantines}{25}
\newcommand{\PThreeNoSpineDistinctHashes}{20}
\newcommand{\PThreeNoSpineBTLinked}{9}
\newcommand{\PThreeAvailabilityRows}{%
Full $1{,}700{\times}3$ (Astra, Sol H/X) & 5,100 (5,099 lnk.) & Obs. & Obs. & Obs. & -- (OFF) & $Y/M/R$, custody (T\ref{tab:primary}, T\ref{tab:transitions}--T\ref{tab:custody_joint}) \\
Joint guard + \code{high} (Sol/Astra abl.) & 1,920 (1,920 lnk.) & Obs. & Obs. & Sol only & 1,440 ON (938 app.) & $(Y,C,E_{\text{opening}})$, $n{=}239$ (T\ref{tab:joint_yce_1920}) \\
Other 7 Astra abl.\ arms & 1,680 (1,660 ver.) & Obs. & PC/part. & Not exp. & -- (OFF) & Route, AST, effort (T\ref{tab:planc_arms}--T\ref{tab:planc_interactions}) \\
Other frozen + Flash & 1,910 (1,916 wr.) & Obs. & sum./brk. & excl.\ comp. & Flash \code{strict} & Sol/Flash pairs, held-out (T\ref{tab:paired}, T\ref{tab:heldout}) \\
\midrule
\textbf{Mutually exclusive sum} & \textbf{10,610} & Obs. & -- & -- & -- & Written 10,616; closed+ver.\ 10,590 \\
Outage overlap (8 earlier arms) & 289 wr.\ (283 cl.) & Obs. & -- & -- & -- & First-valid sens.\ (T\ref{tab:first_valid}, non-additive) \\
Terminal-window audit (Row 1 subset) & 44 clips ($\times 2$) & Obs. & Obs. & -- & -- & Blind human+VLM (App.~\ref{app:r3_audit}, non-add.) \\
}
\newcommand{\PThreeJointYCERows}{%
Sol strict & 116 (116/0) & 124 & 11 (6) & 81 / 15 / 17 & 3 zero-app., 8 no-chk (0 blind) \\
Sol selective & 146 (146/0) & 94 & 10 (9) & 60 / 6 / 18 & 7 blind, 3 no-chk \\
Sol advisory & 163 (163/0) & 77 & 9 (6) & 50 / 5 / 13 & 4 refused-app., 5 no-chk \\
Sol high (guards off) & 167 (166/0) & 73 & 12 (10) & 50 / 1 / 10 & 12 unmeasured (guards OFF) \\
\midrule
Astra strict & 179 (179/0) & 61 & 16 (15) & 35 / 2 / 8 & \textbf{7 all-pass}, 5 zero-app., 4 no-chk \\
Astra selective & 206 (205/1) & 34 & 11 (9) & 20 / 1 / 2 & 5 blind, 6 no-chk \\
Astra advisory & 215 (215/0) & 25 & 8 (4) & 14 / 1 / 2 & 1 blind, 1 refused, 6 no-chk \\
Astra high (guards off) & 202 (201/1) & 38 & 16 (15) & 15 / 1 / 6 & 16 unmeasured (guards OFF) \\
}
\newcommand{\PThreeSolResourceRows}{%
Astra \code{high} $-$ Sol \code{high} full & 1698 & $-0.01$ $[-2.81, 2.75]$ & $-57.81$ $[-97.52, -19.23]$ & $-85.23$ $[-153.58, -21.43]$ \\
Sol \code{high} full $-$ Sol \code{xhigh} full & 1697 & $-0.69$ $[-1.55, 0.13]$ & $+7.12$ $[-5.74, 20.67]$ & $-6.60$ $[-29.11, 16.45]$ \\
High $-$ Medium (Sol) & 240 & $+2.48$ $[0.95, 3.93]$ & $-17.95$ $[-43.97, 7.76]$ & $+83.30$ $[44.21, 117.47]$ \\
High $-$ Mandatory (Sol) & 240 & $-5.02$ $[-8.63, -1.13]$ & $-22.66$ $[-63.95, 23.61]$ & $-639.89$ $[-821.45, -472.31]$ \\
Selective $-$ Strict (Sol) & 239 & $-5.15$ $[-7.96, -2.75]$ & $-17.02$ $[-49.04, 14.60]$ & $-245.77$ $[-373.70, -119.30]$ \\
}
\newcommand{\PThreePlanCResourceRows}{%
High $-$ Mandatory (Astra abl.) & 240 & $-1.57$ $[-3.27, +0.23]$ & $+3.98$ $[-15.25, +23.88]$ & $-26.28$ $[-56.98, +4.00]$ \\
Selective $-$ Strict (Astra abl.) & 240 & $-6.24$ $[-10.09, -2.95]$ & $-27.03$ $[-49.86, -9.15]$ & $-162.11$ $[-286.97, -64.88]$ \\
High $-$ Medium (Astra abl.) & 240 & $+8.16$ $[+5.95, +10.34]$ & $+5.68$ $[-21.51, +29.49]$ & $+192.14$ $[+161.77, +221.69]$ \\
xhigh $-$ High (Astra abl.) & 240 & $+4.77$ $[+2.37, +7.03]$ & $+2.45$ $[-13.22, +18.48]$ & $+183.43$ $[+131.56, +231.96]$ \\
}
\newcommand{\PThreeWitnessPairRows}{%
C varies & Astra \code{strict}, \code{hang_mugs_random}, \code{finished} & L0: $Y=0$, \code{success}, \code{all_pass} (1/8 app., 3R/4U veto) & L3: $Y=0$, \code{failure}, \code{all_pass} (2/11 app., 2R/7U veto) \\
Y varies & Astra \code{selective}, \code{hang_mugs}, \code{finished} & L0: $Y=0$, \code{success}, \code{blind_open} (4/4 app., 0R/0U veto) & L4: $Y=1$, \code{success}, \code{blind_open} (2/2 app., 0R/0U veto) \\
E varies & Astra \code{selective}, \code{organize_table}, \code{finished} & L1: $Y=0$, \code{failure}, \code{blind_open} (3/7 app., 4R/0U veto) & L3: $Y=0$, \code{failure}, \code{all_pass} (1/4 app., 3R/0U veto) \\
}
\newcommand{\PThreeNonRedRows}{%
Applied $>0$ (all) & 938 & 55/136 & 12/161 & 41/138 \\
Applied $>0$ (mode-fixed) & 938 & 22/167 & 11/159 & 41/139 \\
Applied $>0$ (\code{finished} only) & 234 & 1/49 & 11/46 & 10/50 \\
Applied $>0$ (drop 2 tasks) & 782 & 42/109 & 2/131 & 35/107 \\
}
\newcommand{\PThreeHeldOutRows}{%
DeepSeek v4.1 Flash (3 arms) & 710/716 (708 lnk.) & 62 (60 PC) & Not exp.\ (373 turn) & Custody 411; \code{strict} 93/121 app.\ (0 bl.) \\
Sol \cname{Basic composed} & 240/240 (240 lnk.) & 141 (140 int.) & Unmapped (alt.\ loop) & Custody/opening unmapped \\
Sol other 4 non-guard arms & 960/960 (960 lnk.) & 481 (479 PC) & Sum.\ only (11 oth., 4 time) & Custody 418 MG; opening OFF \\
Astra abl.\ other 7 arms & 1,680 (1,660 ver.) & 1,398 (1,392 PC) & PC + 267 fail + 6 pass unexp. & Per-ep.\ custody not exp.; opening OFF \\
}
\newcommand{\PThreeGateHeteroRows}{%
Sol wins ($+1$) & 7 & 39 & 4 & 50 \\
Sol ties ($0$) & 31 & 130 & 8 & 169 \\
Sol loses ($-1$) & 5 & 11 & 4 & 20 \\
\midrule
Astra total & 43 & 180 & 16 & 239 \\
}
\newcommand{\PThreeHolmTwelveSelStrict}{1.000}
\newcommand{\PThreeHolmTwelveAdvStrict}{1.000}
\newcommand{\PThreeHolmTwelveRoute}{$4.58{\times}10^{-5}$}
\newcommand{\PThreeHolmTwelveServo}{0.041}
\newcommand{\PThreeHolmTwelveVanilla}{0.735}
\newcommand{\PThreeHolmTwelveMedium}{1.000}
\newcommand{\PThreeHolmTwelveXhigh}{0.0054}
\newcommand{\PThreeRThreeClips}{44}
\newcommand{\PThreeRThreeUpperPct}{20.6}
\newcommand{\PThreeRThreeSignP}{0.0078}
\newcommand{\PThreeRThreeMeanHeadConf}{2.31}
\newcommand{\PThreeRThreeMeanWristsConf}{2.88}
\newcommand{\PThreeRThreeSummaryRows}{%
Declared failure ($n=8$) & \code{fail} / $Y=0$ & 0/8 (4 rew., 1 ins.) & 0/8 (8, 2.88) & 0/8 (8, 3.00) & 0 / 0 / 0 \\
Conflict $M$ ($n=16$) & \code{succ} / $Y=0$ & 13/16 (0 rew., 1 ins.) & 15/16 (0, 2.31) & 16/16 (0, 2.88) & 13 / 15 / 16 \\
Passed control ($n=20$) & PC / $Y=1$ & 13/20 (0 rew.) & 1/20 (19, 2.65) & 0/20 (20, 2.60) & 20 / 18 / 18 \\
}
\newcommand{\PThreeRThreeConsistencyRows}{%
Raw condition (3-class, head) & 44 & 29/44 (65.9\%) & $+0.3617$ & $+0.5422$ & -- \\
Raw condition (3-class, wrists) & 44 & 28/44 (63.6\%) & $+0.3071$ & $+0.5155$ & -- \\
Raw condition (binary, wrists) & 44 & 28/44 (63.6\%) & $+0.3071$ & $+0.2742$ & $+0.2727$ \\
Raw \code{next_action} (4-class, wrists) & 44 & 18/44 (40.9\%) & $+0.1488$ & $+0.2657$ & -- \\
Raw \code{next_action} (\code{rework} binary, wrists) & 44 & 20/44 (45.5\%) & $+0.1081$ & $-0.0154$ & $-0.0909$ \\
Object-state (arm-home reclass, head) & 44 & 39/44 (88.6\%) & $+0.7015$ & $+0.8597$ & -- \\
Object-state (arm-home reclass, wrists) & 44 & 39/44 (88.6\%) & $+0.6875$ & $+0.8611$ & -- \\
Object-state (binary, wrists) & 44 & 39/44 (88.6\%) & $+0.6875$ & $+0.8215$ & $+0.7727$ \\
Object-state ($+$ \code{R004}/\code{R031} process, wrists) & 44 & 41/44 (93.2\%) & $+0.7988$ & $+0.9179$ & -- \\
Non-truncated $n=24$ (raw/arm-home, wrists) & 24 & 21/24 (87.5\%) & $+0.7429$ & $+0.8357$ & -- \\
Non-truncated $n=24$ ($+$ \code{R004}/\code{R031}, wrists) & 24 & 23/24 (95.8\%) & $+0.9091$ & $+0.9460$ & -- \\
\midrule
VLM intra-auditor ($\text{head}\to\text{wrists}$, raw) & 44 & 42/44 (95.5\%) & $+0.9048$ & $+0.9403$ & -- \\
VLM intra-auditor ($\text{head}\to\text{wrists}$, obj.-state) & 44 & 41/44 (93.2\%) & $+0.8151$ & $+0.9164$ & -- \\
}
\newcommand{\PThreeRThreeIntegrityRows}{%
\code{human_baseline_head} & First author (Rd.~1 head) & 5,147 & 44 / 0 & \code{e2c9d5607d5894cd...} & 26 / 18 / 0 \\
\code{human_baseline_wrists} & First author (Rd.~2 wrists, 12 notes) & 6,400 & 44 / 0 & \code{d3331d98e4e25115...} & 26 / 18 / 0 \\
\code{vlm_astra63_head} & Offline Astra VLM (Rd.~1 head) & 10,678 & 44 / 0 & \code{617e4b96ff5ab866...} & 16 / 27 / 1 \\
\code{vlm_astra63_wrists} & Offline Astra VLM (Rd.~2 wrists) & 12,597 & 44 / 0 & \code{b703ce4cc4d75694...} & 16 / 28 / 0 \\
}

\begin{document}
\maketitle
\begin{abstract}
We present LongRua-Mech, a training-free, contract-governed robot-use agent runtime built on an explicit architectural separation: policy agency above, deterministic physical accountability below. Unconstrained code-as-policy agents can transport after an empty grasp, act on stale viewpoints, or place slow model turns inside contact loops, whereas mandatory templates restrict multi-axis manipulation. Backed by frozen SAM~3 perception, LongRua-Mech's layered runtime (L0--L5) pairs episode-local Python composition with (i)~a dual-ingress recursive observation allowlist satisfying conditional metadata noninterference and byte-identical static prompts; (ii)~a motion-versioned \code{HostCustodyLedger} and strong-Kleene three-valued evidence algebra ($F \prec U \prec T$) decoupled from configurable release admission rules $A(s)$ (\code{strict}, \code{selective}, \code{advisory}) across four generic support geometries (planar, container, hanging, seated insertion); and (iii)~geometry-preconditioned transfer routing alongside read-only multi-view wrist triangulation and a native-rate (25\,Hz) residual-monitored contact servo. On the four-dimension RoboDojo-Sim Agent Track (1,700 episodes, 46 ledgers, single seed; Open not evaluated on this track), GPT-6.3 Astra \code{high} achieves \PrimaryScore{} Score / \PrimarySR\% equal-dimension SR (\ObsAstraSR\% pooled) locally (default guards off; fail-safe refinement, 0/815 accepted; pending official verification in \code{XPolicyLab\#292}). Across \PThreePrimaryTotal{} scored episodes, matched ablations show \PairBareDelta{}\,pp (GPT-6.2 Sol) and $+19.25$\,pp (Astra) over minimal stepwise control, \PairRouteDelta{}\,pp from optional over mandatory routing and \PairBundleDelta{}\,pp over bundled \code{no_servo} on Sol, and $+12.55$\,pp (Sol) / $+11.30$\,pp (Astra) recovery from \code{selective} over \code{strict} admission. Clean-room fixtures verify 200/200 blind-release refusal and $\le$\WristMaxError\,mm refinement accuracy, and a supplementary audit notes evaluator port-closure effects on finish declarations.
\end{abstract}

\begin{figure}[!ht]
\centering
\includegraphics[width=\linewidth]{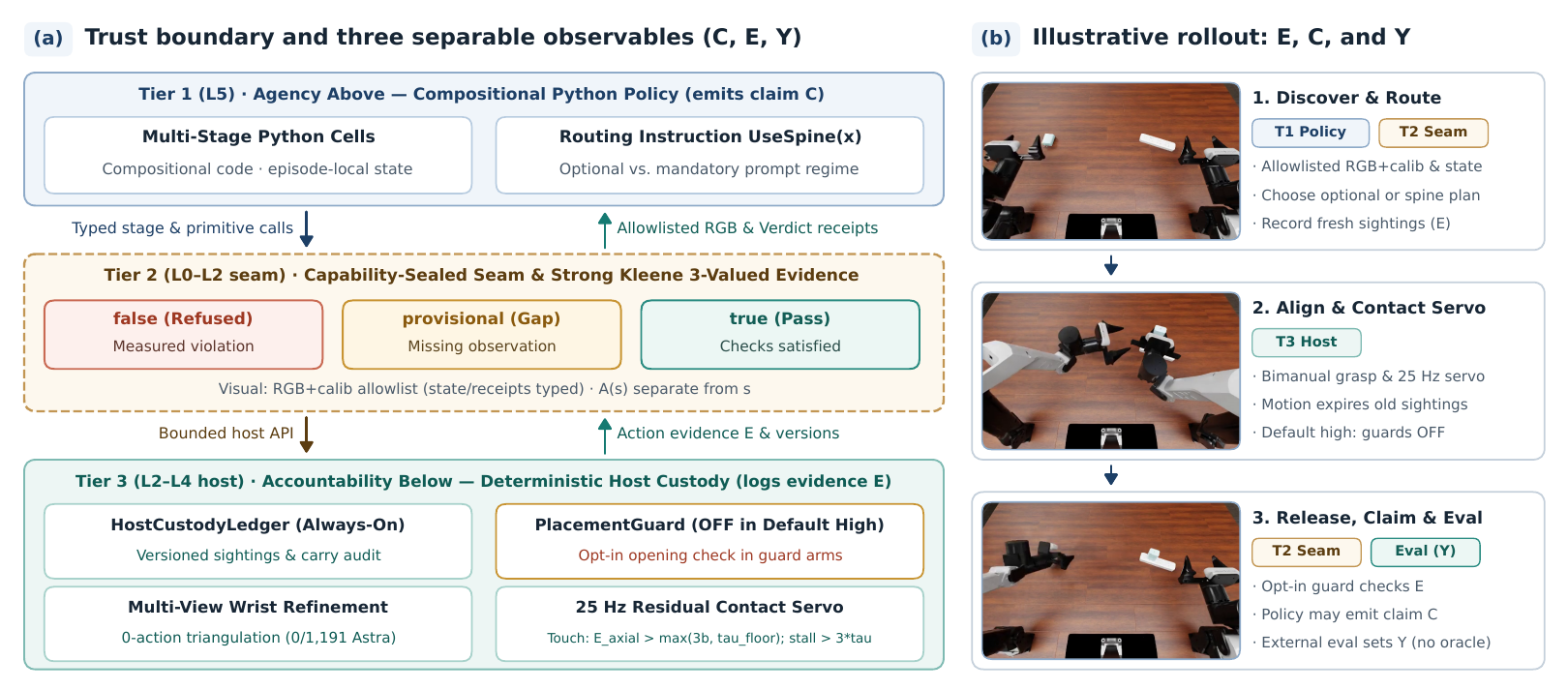}
\caption{\textbf{LongRua-Mech runtime architecture: agency above, accountability below.} (a)~Layered separation between episode-local Python policy composition (Tier~1), a capability-sealed observation seam with strong-Kleene three-valued evidence aggregation (Tier~2), and deterministic host custody, opt-in release guards, wrist triangulation, and 25\,Hz contact control (Tier~3). Default \code{high} keeps custody logging active and disables \code{PlacementGuard} opening vetoes (\code{host_guards=False}); opt-in guard arms isolate release admission rules. (b)~Illustrative bimanual charger rollout showing routing, motion-induced sighting expiry, release checks, terminal claims, and independent external evaluation ($Y$).}
\label{fig:teaser}
\end{figure}

\section{Introduction}
\label{sec:intro}

Physical manipulation requires selecting reachable grasps, verifying object retention after contact, and guiding tight clearances from live visual and proprioceptive feedback. Training-free robot-use agents express plans as executable code or structured motion targets over visual and kinematic primitives \citep{liang2023cap,zhang2026astra,isola2026rua}. Yet unconstrained agent interfaces fail along two opposing axes. When a language-model policy emits free-form scripts over raw simulator APIs, it can transport after an empty grasp, plan from stale viewpoints invalidated by contact, leak internal task metadata across episode boundaries, or incur high token and latency overhead by placing model turns inside every servo increment \citep{singh2023progprompt,huang2024rekep}. Conversely, forcing every scene into a fixed pick-and-place or keypose template removes the multi-axis reorientation, constrained packing, and non-prehensile flexibility required for long-horizon bimanual control. Recent harness and runtime-contract studies highlight interface sensitivity, execution monitors, and hidden failure modes \citep{meyer1992contract,leucker2009verification,wang2026auriga,wang2026justrua,pakdamansavoji2026opencap}, underscoring the need for a task-agnostic runtime that preserves compositional planning while enforcing verifiable physical contracts below the policy boundary.

\paragraph{Agency above, accountability below.}
We present \textbf{LongRua-Mech}, a training-free, contract-governed robot-use agent runtime built around an explicit boundary between high-level programmatic planning and deterministic host-side accountability (Figure~\ref{fig:teaser}). Above a capability-sealed trust boundary, a reasoning policy composes episode-local Python cells that inspect whitelisted views, select arms, invoke a geometry-preconditioned transfer routine, or synthesize custom multi-stage motions. Below the boundary, a deterministic host runtime backed by frozen SAM~3 perception \citep{carion2025sam3} tracks motion-versioned sighting custody, aggregates sensor checks under strong-Kleene three-valued logic ($F \prec U \prec T$), evaluates opt-in geometry-typed release admission (\code{PlacementGuard}), runs zero-action multi-view wrist triangulation, and executes a unified 25\,Hz residual-monitored contact servo. The policy receives only recursively allowlisted observations, while the external evaluator retains exclusive authority over physical stepping, episode termination, and scoring.

\paragraph{Contributions.}
We design and evaluate LongRua-Mech across \PThreePrimaryTotal{} primary scored RoboDojo episodes (Figure~\ref{fig:teaser}; Table~\ref{tab:primary}):
\begin{enumerate}
    \item \textbf{Capability-sealed observation boundary and noninterference} (\S\ref{sec:problem}, Appendix~\ref{app:boundary}, Proposition~\ref{prop:noninterference}, Table~\ref{tab:allowlist}): We enforce a symmetric dual-ingress recursive allowlist blocking internal task identifiers, layout seeds, depth images, instance masks, and ground-truth poses, yielding a byte-identical static prompt prefix (\code{8d314598...}) across tasks and complete episode-boundary state resets.
    \item \textbf{Motion-versioned custody, three-valued evidence algebra, and decoupled release admission} (\S\ref{sec:method}, Tables~\ref{tab:layers}, \ref{tab:cleanroom_guard}--\ref{tab:cleanroom_kleene}): We formalize an always-on \code{HostCustodyLedger} that invalidates stale sightings on arm motion or contact, strong-Kleene conjunction ($F \prec U \prec T$) separating measured violations from missing channels, and configurable release admission rules $A(s) \in \{\text{\code{strict}}, \text{\code{selective}}, \text{\code{advisory}}\}$ across four generic support geometries (\code{planar}, \code{container}, \code{hanging}, \code{seated_insertion}) with zero task-specific branches.
    \item \textbf{Preconditioned routing, multi-view wrist triangulation, and 25\,Hz contact control} (\S\ref{sec:method}): We pair optional geometry-preconditioned transfer routing (\code{acquire}, \code{transfer}, \code{pick_and_place}) with calibrated read-only wrist triangulation and a unified native-rate (25\,Hz) residual-monitored \code{ContactBackend} across five contact modes (\code{insert}, \code{grasp}, \code{place}, \code{press}, \code{turn}).
    \item \textbf{RoboDojo Agent Track evaluation and cross-generation ablations} (\S\ref{sec:experiments}, Table~\ref{tab:primary}, Figures~\ref{fig:route}--\ref{fig:physics}): On the four-dimension RoboDojo-Sim Agent Track, GPT-6.3 Astra \code{high} reaches \PrimaryScore{} Score / \PrimarySR\% equal-dimension SR (\ObsAstraSR\% pooled) locally. Across matched ablations, LongRua-Mech outperforms minimal stepwise control by \PairBareDelta{}\,pp on GPT-6.2 Sol and $+19.25$\,pp on Astra; on Sol, it adds \PairComposedDelta{}\,pp over \cname{Basic composed}, \PairRouteDelta{}\,pp from optional over mandatory routing, and \PairBundleDelta{}\,pp over bundled \code{no_servo}; and \code{selective} admission recovers $+12.55$\,pp (Sol) / $+11.30$\,pp (Astra) over \code{strict} alongside quantified blind-opening exposure. Clean-room fixtures verify 200/200 blind-release refusal and $\le$\WristMaxError\,mm refinement accuracy, while a sealed 2,640-episode Astra ablation suite characterizes a cross-generation capability--scaffolding shift alongside a supplementary termination-claim audit (\S\ref{sec:finish}, Appendix~\ref{app:finish}).
\end{enumerate}

\paragraph{Submission configuration and scope.}
{\raggedright This report documents the LongRua-Mech runtime submitted to the RoboDojo Agent Track (adapter PR~\href{https://github.com/XPolicyLab/XPolicyLab/pull/292}{\code{XPolicyLab\#292}}, pending official verification; code repository at \href{https://github.com/LongShine-AI-Research/LongRua-Mech}{\code{LongRua-Mech}}, tag \code{freeze/freeze08-astra63-20261215}, commit \code{872e05a}). Following the four-dimension Agent Track protocol (single seed; Open is not evaluated on this track) with frozen SAM~3, default \code{high} keeps \code{HostCustodyLedger} and the noninterfering seam active while leaving \code{PlacementGuard} opt-in (\code{host_guards=False}) for throughput. We keep runtime ablations distinct from the planner upgrade (\PairAstraDelta{}\,pp reflects Astra vs.\ Sol across separate service periods; \cname{Basic composed} was evaluated on Sol and omitted from the Astra ablation suite). On the 240-episode Astra ablation slice, individual procedural toggles around \code{high} (84.17\%; all six higher non-\code{xhigh} differences lie within the $\sim$9.8\,pp unclustered MDE, Table~\ref{tab:planc_arms}) reflect the stronger planner selectively bypassing optional templates alongside conservative fail-safe fallback. Statistical, provenance, terminal-window audit, deferred-intervention, and external boundaries appear in Section~\ref{sec:limitations}.\par}

\section{Problem formulation and information boundary}
\label{sec:problem}
At turn $t$, the policy receives task instruction $d$, authorized sensor fields $o_t$, action receipts $r_t$, and episode-local history $m_t$. Let $\xi_t$ denote excluded metadata, including the evaluator's internal task identifier, layout seed, hidden object poses, and ground-truth score. The upstream adapter delivers a wire message $w_t=(d,o_t,r_t,\xi_t)$. A fixed configuration $\kappa$ determines the tool interface, runtime enforcement flags, and static prompt prefix. With projected input $x_t=\Pi(w_t)$ and host state $h_t$, each episode evolves as
\begin{align}
 u_t &= S_\kappa(x_t,m_t), & c_t &\sim K_\theta(\cdot\mid u_t),\label{eq:context}\\
 (a_{t,1:k_t},q_t,h_{t+1}) &= \mathcal H_\kappa(c_t,h_t,x_t,\omega_t), &
 m_{t+1} &= U(m_t,c_t,q_t).\label{eq:host}
\end{align}
Here $u_t$ is the serialized policy context, $c_t$ is a Python cell emitted by the reasoning model $K_\theta$, $a_{t,1:k_t}$ is the sequence of admitted host primitives ($k_t=0$ for read-only inspection), and $q_t$ is the structured host receipt. The disturbance stream $\omega_t$ captures simulator dynamics and intervening sensor updates during cell execution.

\subsection{Dual-ingress observation projection and noninterference}
Both evaluator- and policy-side adapters apply the same recursive allowlist $\Pi$ and validate field names and tensor shapes at every level (Table~\ref{tab:allowlist}). Only calibrated RGB images, camera intrinsics and extrinsics, joint states, end-effector poses, official detailed task instructions, and step/lag receipts cross the seam; simulator depth maps, instance masks, ground-truth object poses, task names, seeds, and layout IDs have no schema field. Writing the initial prompt as $b_\kappa\Vert\delta\Vert d$, conditional metadata noninterference holds across identical visible bytes and fixed sampling kernels (Proposition~\ref{prop:noninterference} and proof in Appendix~\ref{app:boundary}), verifying byte-identical static prefixes across audited tasks while recognizing that instructions, RGB frames, and forwarded step limits can still hint at task family and prefix hashes alone do not exclude upstream timing or provider variation.

\subsection{Episode-local state ownership, termination, and observability}
Every episode resets its Python namespace, message history, perception cache, and custody ledger. The external evaluator retains exclusive authority over physical stepping, \code{TASK_ENV.is_episode_end()}, and \code{TASK_ENV.take_action(...)}, assigning external binary success $Y_i\in\{0,1\}$ and continuous Score $\in[0,100]$ without trusting episode-local declarations. An episode ends via evaluator port closure (\code{action_port_closed}), explicit agent \code{finish} declarations (\code{success}, \code{failure}, or \code{stuck}), or auxiliary harness caps (\code{turn_budget}, \code{time_budget}, \code{codex_exited}/\code{other}, plus one missing Astra ablation timeout reason).

To avoid conflating perceptual blind spots with physical outcomes across the boundary, we distinguish: (i)~\emph{measured violations} ($F$, falsified geometric predicates on fresh views), (ii)~\emph{missing evidence} ($U$, absent or motion-expired sightings, never implying physical failure), (iii)~\emph{measured passes} ($T$), (iv)~\emph{host interventions} (opening vetoes, custody markers, local contact stops), (v)~\emph{unobserved physical outcomes} (absent independent object-state ground truth), (vi)~\emph{external evaluation} ($Y_i$, Score), and (vii)~\emph{observed completion declarations} ($C_i^{\mathrm{obs}}\in\{0,1\}$). Host evidence $E=(E_{\text{custody}}, E_{\text{opening}})$ thus tracks verified or missing sensing conditions rather than verified object drops. The supplementary three-state termination partition, four-rule logging contract, and \PThreePrimaryTotal{}-episode cohort availability matrix (Table~\ref{tab:availability}) are detailed in Appendix~\ref{app:finish}.

\section{Runtime architecture: LongRua-Mech}
\label{sec:method}

\subsection{Design principles and layered authority}
LongRua-Mech separates high-level program orchestration from deterministic physical accounting across six authority layers (L0--L5; Table~\ref{tab:layers}), supported by a separate ledger-verified evaluation control plane (\code{ctl/}). Rather than wrapping raw simulator primitives inside prompt-only hints, the runtime addresses three recurring failure axes at the boundary between language-model code synthesis and manipulation:
\begin{itemize}
    \item \textbf{Adoption gap}: Exposing grasp checks or custody state purely as optional prompt advice lets open-ended scripts proceed after empty closes. Motion-versioned custody tracking therefore lives inside the mandatory host execution path.
    \item \textbf{Trust-boundary leakage}: Advisory rules alone cannot isolate internal task identifiers or stop generated cells from acting on stale viewpoints captured before arm contact. Dual-ingress projection strips excluded metadata, motion invalidates prior sightings at the host, and opt-in release guards enforce typed refusals below the policy boundary.
    \item \textbf{Agency--rate tradeoff}: Placing LLM turns inside every small displacement incurs multi-second latency without physical responsiveness, whereas mandatory pick-and-place templates block multi-axis reorientation and constrained packing. Decoupling geometry-preconditioned transfer routing from a native-rate (25\,Hz) residual contact loop preserves planning freedom and responsive contact control.
\end{itemize}

\begin{table}[!htbp]
\centering\small
\caption{\textbf{Layered authority allocation in LongRua-Mech.} Policy cells compose stages above the boundary (L5), while the deterministic host runtime owns observation projection, versioned custody, three-valued release evidence, refinement, and 25\,Hz contact execution (L0--L4). Layers L0--L5 denote logical authority boundaries rather than 1-to-1 package directories (in commit \code{872e05a}, \code{custody.py} and \code{guards.py} reside in \code{runtime/}, \code{refine.py} in \code{protocol/robodojo/}, and \code{Sighting} types in \code{evidence/}).}
\label{tab:layers}
\begin{tabular*}{\linewidth}{@{\extracolsep{\fill}}lL{0.44\linewidth}L{0.42\linewidth}@{}}
\toprule
Layer & Responsibility & Output \\
\midrule
L0 & Apply recursive observation allowlist and forward native steps. & \code{ObservationEnvelope} and step receipt. \\
L1 & Extract 2D/3D target estimates from calibrated RGB views and frozen SAM~3 \citep{carion2025sam3}. & \code{Sighting} or explicit evidence gap. \\
L2 & Maintain motion-versioned custody, strong-Kleene gates, and geometry-typed predicates. & Typed \code{Gate} ($F \prec U \prec T$) and \code{Verdict}. \\
L3 & Execute preconditioned spine stages, zero-action triangulation, and 25\,Hz contact servoing. & Bounded motion and physical receipts. \\
L4 & Run sandboxed Python cells, track step reserves, and enforce opt-in \code{PlacementGuard}. & Cell receipt or non-overridable refusal. \\
L5 & Read official instruction and compose episode-local cells or stop reports. & Program cell $c_t$ or optional $C_i^{\mathrm{obs}}$. \\
\bottomrule
\end{tabular*}
\end{table}

\subsection{Motion-versioned custody and three-valued evidence algebra}
\label{sec:custody}
\code{HostCustodyLedger} tracks monotonic motion version $v$, fresh sighting set $\mathcal{O}_{\mathrm{fresh}}$, per-arm unresolved missed-grasp markers $g_a\in\{0,1\}$, remaining native step budget, and an episode-local journal. Whenever a phase advances $n>0$ native steps or detects contact flag $c$, the host increments the version and expires prior perceptual sightings deterministically:
\begin{equation}
 (v^+, \mathcal{O}_{\mathrm{fresh}}^+) =
 \begin{cases}
  \bigl(v+\max(1,n),\,\emptyset\bigr) & \text{if } n>0 \text{ or } c,\\
  (v,\,\mathcal{O}_{\mathrm{fresh}}) & \text{otherwise.}
 \end{cases}
 \label{eq:custody}
\end{equation}
Stale viewpoints may guide replanning but cannot certify release support after displacement. Negative hold verdicts set $g_a=1$, confirmed holds clear $g_a=0$, unknown holds preserve $g_a$, and commanding transport while $g_a=1$ logs \code{unverified_carry}. Episode custody summarizes integer marker counts $E_{\text{custody}}=(n_{\mathrm{mg}}, n_{\mathrm{uc}})$. Crucially, custody markers record \emph{missing or unresolved verification} rather than verified physical drops: object slip, visual glitches, and empty grippers emit identical flags, and host predicates inspect program-supplied target arguments without an external oracle verifying which scene object the policy intended.

For each required predicate channel $j$ with fresh availability indicator $a_j\in\{0,1\}$ and physical predicate $f_j(x_j)\in\{0,1\}$, the host assigns a strong-Kleene three-valued state $s_j\in\{F,U,T\}$ \citep{kleene1952meta}, ordered by $F\prec U\prec T$ (measured violation $\prec$ missing evidence $\prec$ measured pass), and aggregates conjunction by minimum:
\begin{equation}
 s_j = \begin{cases}U & a_j=0,\\T & a_j=1\text{ and } f_j(x_j),\\F & \text{otherwise},\end{cases}
 \qquad s=\min_j s_j .
 \label{eq:gate}
\end{equation}
Under $F \prec U \prec T$, any measured violation strictly dominates missing telemetry ($F \land U = F$), preventing absent views from masking a geometric failure, while absent channels block pass certification ($T \land U = U$, \code{provisional}). Preserving three distinct downstream responses---refusing violations, requesting fresh observation on gaps, and certifying passes---requires at least three ordered states (two boolean flags), without claiming optimality for aggregate SR.

\subsection{Geometry-typed release admission}
\label{sec:gate}
To eliminate false refusals on non-tabletop placements while keeping the runtime task-agnostic, \code{PlacementGuard} dispatches release checks over four generic \code{SupportGeometry} types with zero task-name or object-name branches:
\begin{itemize}
    \item \textbf{Planar support} (\code{planar}). Checks active object retention, upright tilt bounds, separate object/receptacle sightings, oriented footprint containment, and planar landing height band.
    \item \textbf{Volumetric container} (\code{container}). Verifies retention, horizontal aperture containment, and cavity height band for bins and boxes without requiring bottom-floor contact or upright verticality.
    \item \textbf{Hanging engagement} (\code{hanging}). Verifies retention, proximity to the hook or peg anchor, and contact engagement while permitting non-vertical release poses.
    \item \textbf{Seated insertion} (\code{seated_insertion}). Checks retention, verified insertion depth, and contact engagement, plus optional lateral ($3.0\,\mathrm{mm}$) and angular ($2.0^\circ$) alignment checks when observed.
\end{itemize}
Host settings pin the guard below the trust boundary so generated Python cells cannot disable or bypass check evaluation.

Independent of the verdict $s$ in Eq.~\eqref{eq:gate}, define full fresh observability $o_{\mathrm{all}}=\bigwedge_j a_j\in\{0,1\}$. On non-empty predicate sets, the runtime logs the four reachable pairs $(s, o_{\mathrm{all}})\in\{(T,1),(U,0),(F,1),(F,0)\}$ (written \code{pass}(obs=1), \code{prov.}(obs=0), \code{refused}(obs=1), and \code{refused}(obs=0)), flagging an admitted release as a \emph{blind opening} iff $o_{\mathrm{all}}=0$; empty predicate sets are logged as unchecked (\code{no_opening_checks}). Admission rule $A(s)\in\{0,1\}$ varies independently across \emph{strict} ($A(s)=[s=T]$, permitting zero blind openings among guard-checked non-empty releases by construction), \emph{selective} ($A(s)=[s\neq F]$), and \emph{advisory} ($A(s)=1$, where admitted $(F,0)$ releases---174 Sol, 48 Astra---count in both \code{blind} and \code{refused} totals). Episode-level opening evidence $E_{\text{opening}}$ summarizes these logs into six states (\code{unmeasured_guard_off}, \code{no_opening_checks}, \code{checked_zero_applied}, \code{all_applied_verified}, \code{any_blind_no_refused}, \code{any_refused_applied}). Default \code{high} disables \code{PlacementGuard} (\code{host_guards=False}), leaving opening exposure unmeasured rather than zero. Commit \code{872e05a} ships \code{strict} and \code{advisory}; \code{selective} (\code{LONGMECH_GUARD_MODE=refused_only}) was evaluated via the six-file ablation patch documented in Appendix~\ref{app:boundary}.

\subsection{Geometry-preconditioned transfer routing}
\label{sec:routing_method}
LongRua-Mech exposes atomic primitives alongside a composable transfer template (\emph{spine}: \code{acquire}, \code{transfer}, and \code{pick_and_place}). Under default \code{preconditioned} (optional) routing, the static prompt recommends the spine for rigid single-axis transfers ($\rho_{\mathrm{rig}}$) while advising custom composition for deformable ($\rho_{\mathrm{def}}$), non-prehensile ($\rho_{\mathrm{np}}$), constrained reorientation ($\rho_{\mathrm{rot}}$), or tight-clearance ($\rho_{\mathrm{con}}$) scenes:
\begin{equation}
 \operatorname{UseSpine}(x)=\rho_{\mathrm{rig}}(x)\land\neg\bigl(\rho_{\mathrm{def}}(x)\lor \rho_{\mathrm{np}}(x)\lor \rho_{\mathrm{rot}}(x)\lor \rho_{\mathrm{con}}(x)\bigr).
 \label{eq:route}
\end{equation}
No oracle labels branches. Under \code{mandatory} routing, the prompt mandates invoking \code{pick_and_place} while keeping the identical tool schema. Because prompt edits alter instructions concurrently, AST cell parsing in \S\ref{sec:routing} measures actual invocation frequency, loop depth, and fallback behavior directly alongside non-prehensile tasks with zero template calls.

\subsection{Multi-view wrist refinement and unified \texorpdfstring{25\,Hz}{25 Hz} contact servo}
\label{sec:contact}
Before \code{insert} or \code{press} primitives execute, a read-only zero-action \code{refine_target} callback projects coarse targets into whitelisted calibrated cameras (\code{cam_left_wrist}, \code{cam_right_wrist}, \code{cam_head}) and solves least-squares multi-view ray triangulation \citep{hartley2004multiview,tsai1989handeye}:
\begin{equation}
 \left(\Sum_i w_i P_i\right)\hat p=\Sum_i w_iP_i o_i, \qquad P_i=I-b_i b_i^\top,
 \label{eq:triangulation}
\end{equation}
where $w_i=1$ in commit \code{872e05a}. Candidates passing geometric consistency ($\ge 2$ valid views, ray convergence angle $\ge 5.0^\circ$, triangulation RMS $\le 3.0\,\mathrm{mm}$, reprojection error $\le 2.5\,\mathrm{px}$, and tangent-plane patch ZNCC $\ge 0.50$) within the acceptance envelope update the target online; occluded or low-confidence attempts return the coarse target unchanged with structured \code{refinement_telemetry}, and the fallback axial-offset probe logs \code{axial_shadow} in shadow-only mode without modifying the target.

All five contact modes (\code{insert}, \code{grasp}, \code{place}, \code{press}, \code{turn}) share a unified \code{ContactBackend} servo (\code{RoboDojoContactBackend} at 25\,Hz in RoboDojo-Sim). Calibrated to the $0.2\,\mathrm{mm}$ IK position tolerance, the servo advances at $2.5\,\mathrm{mm}$ per free-space step, slows to $0.5\,\mathrm{mm}$ probing increments near contact, bounds per-contract travel to $80\,\mathrm{mm}$, supports up to a 49-point transverse spiral search, and detects contact after two consecutive axial displacement residual magnitudes $E_{\mathrm{axial}}$ above
\begin{equation}
 E_{\mathrm{axial}}>\tau_{\mathrm{touch}}=\max(3b,\tau_{\mathrm{floor}}),
 \label{eq:contact}
\end{equation}
with noise floor $\tau_{\mathrm{floor}}=0.6\,\mathrm{mm}$ ($3\times$ IK tolerance) and free-motion baseline $b$; separately, two consecutive samples with $E_{\mathrm{axial}} > 3\tau_{\mathrm{touch}}$ (\code{STALL_FACTOR}) trigger a $1\,\mathrm{mm}$ stall backoff and single retry. On any controller where free-motion lag $b$ approaches or exceeds blocked displacement, Eq.~\eqref{eq:contact} structurally ceases to trigger.

\section{Evaluation}
\label{sec:experiments}

\subsection{Experimental protocol and evaluation cohorts}
\label{sec:setup}
Outcomes span four explicit sampling units: (i)~\emph{base tasks} (\XTasks{} total; \HighTasks{} in ablation), (ii)~\emph{task--variant ledgers} (46 full, 24 ablation), (iii)~\emph{episodes} indexed by $(\text{ledger},\text{actual layout ID})$, and (iv)~\emph{applied or vetoed openings}. All primary evaluations use single-seed RoboDojo-Sim layouts \citep{chen2026robodojo,xpolicylab2026} across four dimensions: Generalization (12 base tasks, standard and randomized variants $\times$ 25; 600 episodes), Precision (8 $\times$ 50; 400), Long-Horizon (8 $\times$ 50; 400), and Memory (6 $\times$ 50; 300); Open is not evaluated on this Agent Track \citep{robodojoagenttrack}. Scores scale to 0--100; equal-dimension aggregates weight ledgers equally within each dimension and 25\% per dimension, 46-ledger macro aggregates weight all ledgers equally, and pooled aggregates average over episodes.

Across the full campaign, \PThreeClosedLedgers{} frozen closed ledgers (\PThreeClosedEps{} closed episodes) plus 1 incomplete Flash \code{strict} ledger (6 failed written rows; \PThreeRegisteredLedgers{} registered SHA-256 digests, \PThreeFrozenWritten{} written) combine with the sealed 11-arm Astra ablation suite (\PThreePlanCWritten{} written, \PThreePlanCDone{} strict-verified) to yield \PThreePrimaryTotal{} primary scored episodes (\PThreeAllWrittenTotal{} total written, \PThreeClosedDoneTotal{} closed + strict-verified; full availability partition in Table~\ref{tab:availability}, Appendix~\ref{app:finish}).

\paragraph{Ablation sampling, statistical tiers, and provenance.}
The 240-episode ablation cohort covers 24 task-variant ledgers $\times 10$ layouts (\HighTasks{} base tasks), which score 3.70--5.37\,pp higher on full runs than the 22 unselected ledgers ($n=700$; Table~\ref{tab:sensitivity}), with $\sim$9.8\,pp unclustered two-arm MDE at 80\% power ($q\approx 0.293$). We separate three inferential tiers: (i)~the 18-contrast Sol/Full exact McNemar--Holm family \citep{mcnemar1947sampling} (Table~\ref{tab:paired}) plus base-task cluster bootstraps (20,000 draws, seed 20261214 \citep{efron1993bootstrap}) and cluster sign-flip Holm checks (Table~\ref{tab:sensitivity}); (ii)~the surviving protocol-designated Astra ablation primary interaction (\code{selective} minus \code{strict}, 97.5\% CI; including one exploratory effect-inspected interim look at 890 sealed verified-complete episodes [905 written], deviating from progress/integrity-only monitoring with no stopping, arm change, or selective rerun, plus two later snapshots at 1,520 and 1,560 sealed episodes; Appendix~\ref{app:statistics}); and (iii)~post-hoc Astra ablation contrasts, eight-arm $D$, and within-Astra comparisons. The Astra ablation suite originally scheduled 12 arms (288 jobs) and excluded \cname{Basic composed}, leaving 11 arms (264 jobs, \PThreePlanCWritten{} written, \PThreePlanCDone{} strict-verified) alongside two retained 10/10-scored metadata-incomplete ledgers ($n=239$ 11-arm pairs; $n=220$ strict-verified); the exclusion note (2026-12-15 01:40\,UTC) postdates schedule wave-2 launch (2026-12-14 17:18:52\,UTC). Provenance checks cover 426/426 frozen SHA-256 receipts, 27 deployment manifests, a \PThreeAttemptsTotal{}-row attempt archive, identical static prefixes and core runtimes across the three guard modes save for \code{selective}'s six-file guard gate, \PThreeNoSpineDistinctHashes{} \code{no_spine} prompt digests across 239 linked records, and first-valid outage sensitivity (\PThreeRTwoWritten{} written / \PThreeRTwoClosed{} closed overlaps; Appendices~\ref{app:boundary}--\ref{app:statistics}, Table~\ref{tab:first_valid}).

\subsection{Main RoboDojo Agent Track results}
\label{sec:models}
Table~\ref{tab:primary} summarizes all three complete 1,700-episode runs under identical tool schemas and static prompts (Tables~\ref{tab:models} and~\ref{tab:ledgers}). Under the submitted Agent Track configuration (GPT-6.3 Astra \code{high}, pending official verification in \href{https://github.com/XPolicyLab/XPolicyLab/pull/292}{\code{XPolicyLab\#292}}), LongRua-Mech solves \ObsAstraSolved/1,700 episodes locally: \textbf{\PrimaryScore{} Score / \PrimarySR\% equal-dimension SR} (Generalization 87.89 Score / 84.17\% SR [Standard 89.13 / 85.67\%, Random 86.65 / 82.67\%], Precision 82.41 / 80.25\%, Long-Horizon 92.59 / 90.00\%, Memory 98.83 / 98.67\%), \textbf{89.64 Score / \ObsAstraSR\% pooled}, and \textbf{89.18 Score / 86.39\% 46-ledger macro}. Across the same 1,700 episodes, GPT-6.2 Sol \code{high} scores 74.44 / \ResultHSR\% equal-dim (\ObsHSR\% pooled) and Sol \code{xhigh} scores 76.17 / \ResultXSR\% equal-dim (\ObsXSR\% pooled).

On \PairAstraPairs{} matched layouts, Astra \code{high} gains \PairAstraDelta{}\,pp (\PairAstraCI{}, \PairAstraWins{}W/\PairAstraLosses{}L, +17.72 Score $[11.85, 23.83]$) over Sol \code{high} and +18.55\,pp over Sol \code{xhigh} ($[12.42, 24.94]$). Because planner generation, service period, disabled guards, and missing Astra \cname{Basic composed} co-vary, +20.91\,pp reflects the combined planner upgrade and cannot isolate runtime gains alone. On \TripleN{} three-way layouts, Astra solves \TripleMissSolved/\TripleMissN{} failed by both Sol runs while failing \TriplePassFailed/\TriplePassN{} solved by both, disproving strict nesting across runs.

\begin{table}[!htbp]
\centering\small\setlength{\tabcolsep}{3pt}
\caption{\textbf{Three complete 1,700-episode runs under identical tool interfaces.} A: Astra \code{high} (submitted Agent Track configuration); H: Sol \code{high}; X: Sol \code{xhigh}.}
\label{tab:primary}
\FreezeExpOneTable
\end{table}

\subsection{Architectural ablations and geometry-preconditioned routing}
\label{sec:routing}
\begin{figure}[!htbp]
\centering\includegraphics[width=\linewidth]{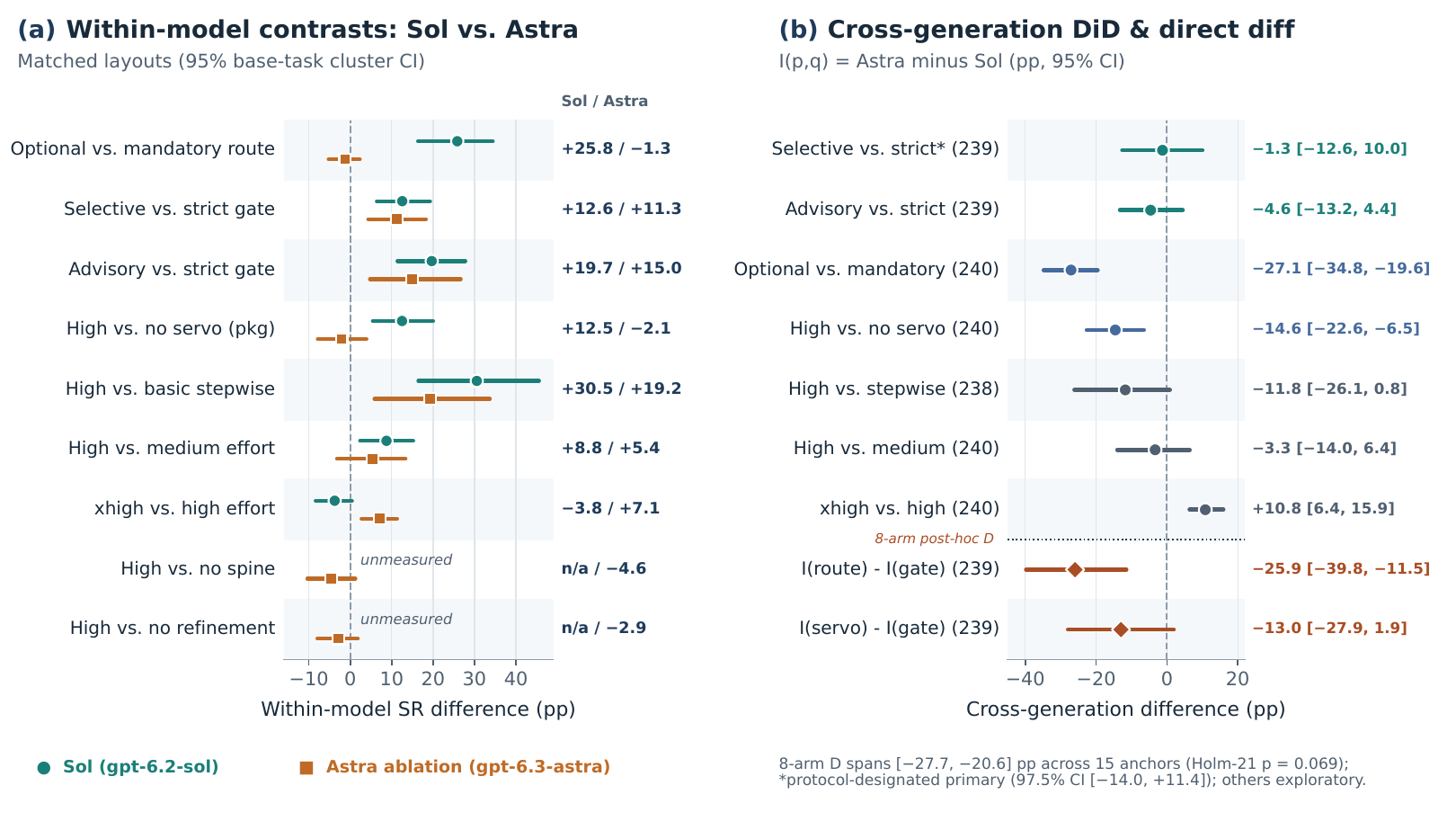}
\caption{\textbf{Architectural contrasts and cross-generation interactions across Sol and the Astra ablation suite.} (a)~Paired SR differences (pp, 95\% CI, two-arm pairwise matched 239--240 layouts; Table~\ref{tab:planc_interactions} uses 4-arm intersections; \code{no_spine} and \code{no_refinement} omitted on Sol). (b)~Four-way interactions $I(p,q)$ (Eq.~\eqref{eq:interaction}, circles; asterisk marks protocol-designated primary) and post-hoc eight-arm direct differences $D$ (diamonds, $n=239$; Holm-21 $p=\PThreeDStressHolm$). Separate periods and wide CIs preclude equivalence.}
\label{fig:route}
\end{figure}

Matched 240-episode ablations across Sol and the Astra ablation suite quantify the contribution of programmatic composition, optional transfer routing, and local control (Figure~\ref{fig:route}, Tables~\ref{tab:sensitivity}, \ref{tab:paired}, and \ref{tab:planc_arms}). Removing compositional primitives and mechanisms in favor of \cname{Basic stepwise} reduces SR sharply across both generations: LongRua-Mech \code{high} outperforms \cname{Basic stepwise} by \PairBareDelta{}\,pp on Sol (cluster Holm $p=0.0043$) and $+19.25$\,pp on Astra ($n=239$). On Sol, the full runtime also gains \PairComposedDelta{}\,pp over \cname{Basic composed} (Holm $0.1155$) and \PairBundleDelta{}\,pp over the bundled \code{no_servo} arm (Holm $0.0718$, shrinking to $-2.08$\,pp on Astra).

Switching Sol \code{high} (\ObsHighSolved/240 = 69.58\%) from optional \code{preconditioned} routing to \code{mandatory} spine execution drops SR to \ObsMandatorySolved/240 (43.75\%): \PairRouteDelta{}\,pp (\PairRouteCI{}, 79W/17L, McNemar Holm \PairRouteHolm{}, cluster flip Holm $p=0.0020$; Figure~\ref{fig:route}a). Both rigid-single-axis (+21.82\,pp) and other (+29.23\,pp) strata favor optional routing (\code{other} minus \code{rigid} $= +7.41$ $[-10.49, 23.94]$; descriptive only as \code{press_by_number} and \code{play_Xylophone} sit in the rigid list). On three ledgers with zero recorded template calls in either arm (\code{press_by_number}, \code{push_T}, \code{push_T_random}), optional routing still gains 30/30 vs.\ 19/30, showing that prompt instruction framing contributes alongside executed templates.

The Astra ablation suite shrinks optional minus mandatory from +25.83\,pp to $-1.25$\,pp ($[-5.22, +2.31]$, 202/240 vs.\ 205/240, $p=0.728$; interaction $-27.08$\,pp $[-34.78, -19.58]$, flip $p=3.81{\times}10^{-6}$; $-22.59$\,pp under Astra \code{full}), while \code{no_spine} reaches 88.75\% (213/240; $+4.58$\,pp vs.\ \code{high}, strict-verified $+3.91$\,pp). Across the 11 Astra ablation arms (Table~\ref{tab:planc_arms}), \code{xhigh} hits 91.25\% and all six higher non-\code{xhigh} differences lie within the $\sim$9.8\,pp unclustered MDE. Consistent with optional scaffolding rather than rigid templates, Astra preferentially composes the underlying primitives directly---invoking \code{pick_and_place} in 14/1,700 full runs (0.82\%) and 0/240 Astra ablation \code{high} runs---while single-mechanism SR deltas on Astra remain unisolated (default \code{high} leaves opening guards opt-in/\code{off}, refinement records 0/815 full-run and 0/1,191 total Astra acceptances, and 25\,Hz servo is unisolated).

\paragraph{AST control-flow and single-site fallback behavior.}
Transitive AST parsing under \code{mandatory_spine} distinguishes invocation depth from static triggers (Table~\ref{tab:compliance}): Astra invokes \code{pick_and_place} in 201/240 runs (83.75\%, 27.92\% first-manipulation; \PThreePivAstStaticSites{} static sites vs.\ \PThreePivAstExecCalls{} executed calls vs.\ Sol 187/240 = 77.92\%, 49.58\%, 1.925/ep). Crucially, \textbf{0/169 Astra single-callsite episodes occur inside loops} (Sol 0/99); instead, \PThreePivAstN/201 triggered Astra runs invoke one outside-loop call (\PThreePivAstRej/\PThreePivAstN{} runtime failures or exceptions), pivot to \code{move_to}, and achieve \PThreePivAstSR\% (133/158) full-group SR (logically bounded to \PThreePivAstCondLo\%--\PThreePivAstCondHi\% conditional SR after those 135 failures; timing latency unmeasured), whereas Sol retries up to 16 sites in 88/187 runs. On the three zero-\code{pick_and_place} ledgers, Astra \code{mandatory} matches \code{high} (29/30).

\subsection{Decoupled release admission: SR versus blind-opening exposure}
\label{sec:accountability}
\begin{figure}[!htbp]
\centering\includegraphics[width=\linewidth]{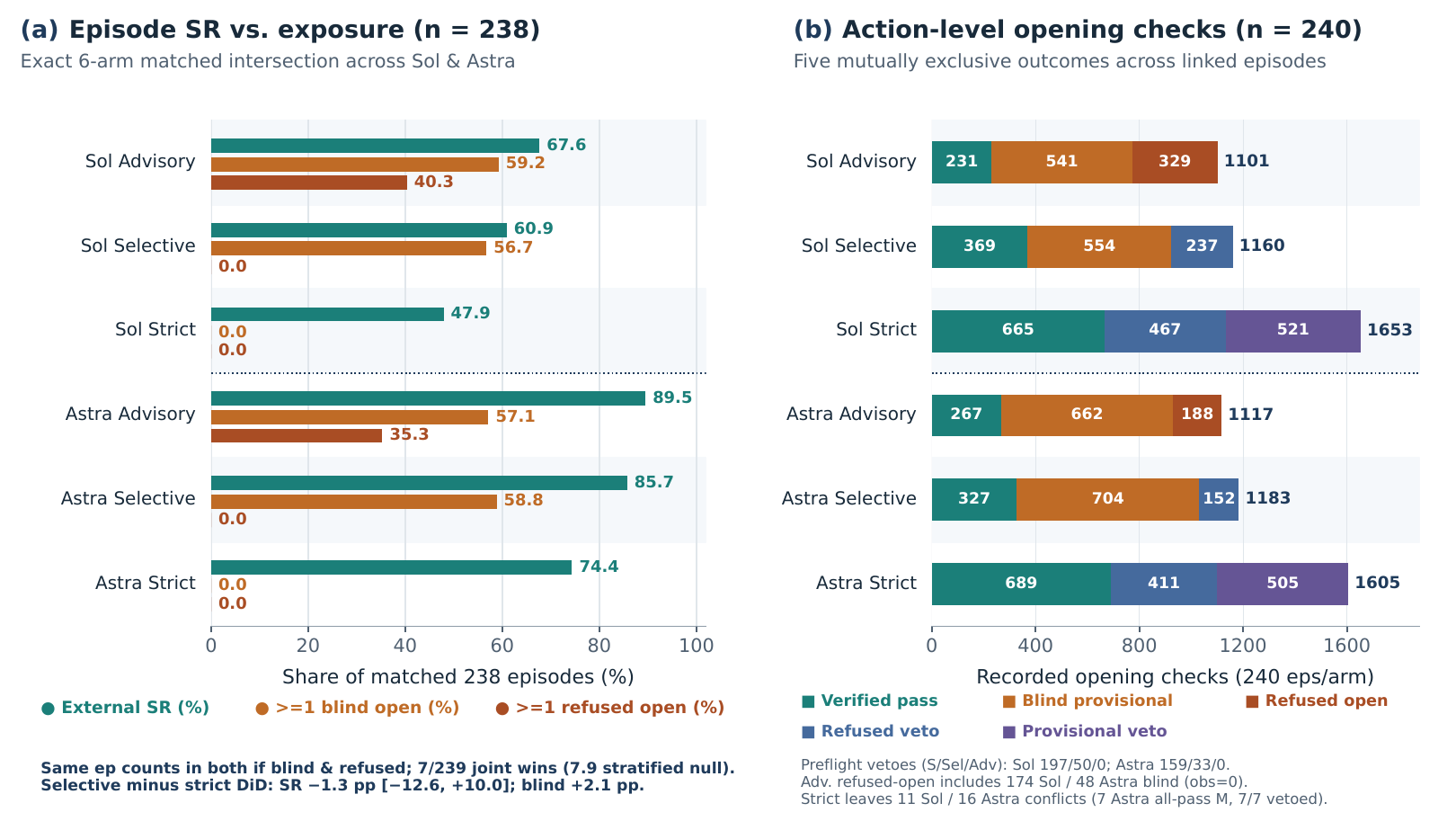}
\caption{\textbf{Episode SR vs.\ action exposure and opening checks across Sol and the Astra ablation suite.} (a)~Six-arm common $n=238$ intersection (same episode can count in both blind and refused; only 7/239 \code{selective} layouts win in both models). (b)~Opening checks across 240 linked episodes/arm (admitted blind includes 174 Sol / 48 Astra unobserved refusals; preflight vetoes occur earlier).}
\label{fig:gate}
\end{figure}

Holding static prefixes (\code{ce5b9a16...}), SAM~3 weights, and core runtime fixed save for \code{selective}'s six-file guard gate reproduces the same SR ordering across batches (Figure~\ref{fig:gate}, Tables~\ref{tab:guard}--\ref{tab:gate238}). On $n=239$ four-way pairs, \code{selective} minus \code{strict} gains $+12.55$\,pp on Sol and $+11.30$\,pp ($[4.39, 18.28]$, $p=0.00058$) on Astra (protocol-designated primary interaction $-1.26$\,pp, 97.5\% CI $[-14.01, +11.35]$, flip $p=0.886$; $+0.42$\,pp under Sol first-valid), while blind-opening exposure jumps $+56.49$\,pp on Sol and $+58.58$\,pp on Astra (interaction $+2.09$\,pp $[-3.37, +7.23]$; 83.9\%/87.0\% among applied-opening runs (135/161, 140/161 at $n=238$)). For episode SR, \code{advisory} minus \code{selective} is $+6.69$\,pp (Sol, Holm $0.458$) and $+3.75$\,pp (Astra, $p=0.200$); under the 19-contrast Astra ablation family, \code{selective} minus \code{strict} yields McNemar Holm $0.0082$ and cluster flip Holm $0.187$. Layout cross-tabulation ($n=239$; Table~\ref{tab:gate_heterogeneity}) cautions against local invariance claims: only \PThreeJointBothWin/239 layouts win in both models (matching \PThreeStratExpWW{} expected under task-stratified exchangeability, $p=\PThreeStratLeftP$), 9 flip opposite directions, and \PThreeSolWinsZeroBlind/50 Sol wins (\PThreeSolWinsZBZeroChk{} with zero opening checks) plus \PThreeAstWinsZeroBlind/43 Astra wins (\PThreeAstWinsZBZeroChk{} zero checks) occur without blind openings.

\subsection{Clean-room verification, operational diagnostics, and cross-generation scaling}
\label{sec:physics}
\paragraph{Clean-room geometry fixtures.}
Constructed fixtures (50 seeds $\times$ 4 scenarios) verify the release guard and strong-Kleene evidence logic separately from benchmark rollouts (Tables~\ref{tab:cleanroom_guard}--\ref{tab:cleanroom_kleene}). Across 200 valid and 200 blind placement requests spanning all four support geometries, \cname{Host typed guard} admits 200/200 valid placements with zero false refusals and blocks 200/200 blind releases, whereas a legacy planar check blocks 150/200 valid non-planar placements and advisory/self-declared rules block only 0--65/200 blind releases. Across 200 constructed cases per failure pattern, \cname{Strong Kleene} ($F \prec U \prec T$) masks 0/200 measured violations, admits 0/200 blind openings, and flags 200/200 missing channels (vs.\ 200/200 masked violations under weak Kleene, 200/200 blind admissions under optimistic Boolean logic, and 0/200 flagged gaps under pessimistic Boolean logic). Separately, synthetic multi-view wrist triangulation achieves $\le$\WristMaxError\,mm maximum target error.

\begin{table}[!htbp]
\centering
\begin{minipage}{\linewidth}
\centering\small\setlength{\tabcolsep}{3pt}
\caption{\textbf{Clean-room guard admission decisions} (200 valid placements across four support geometries; 200 blind requests).}
\label{tab:cleanroom_guard}
\CleanroomGuardTable
\end{minipage}\par\vspace{8pt}
\begin{minipage}{\linewidth}
\centering\small\setlength{\tabcolsep}{3pt}
\caption{\textbf{Clean-room three-valued evidence aggregation} on constructed inputs (200 per scenario).}
\label{tab:cleanroom_kleene}
\CleanroomKleeneTable
\end{minipage}
\end{table}

\paragraph{Online refinement, 25\,Hz residual loop, and wall-time scaling.}
\begin{figure}[!htbp]
\centering\includegraphics[width=\linewidth]{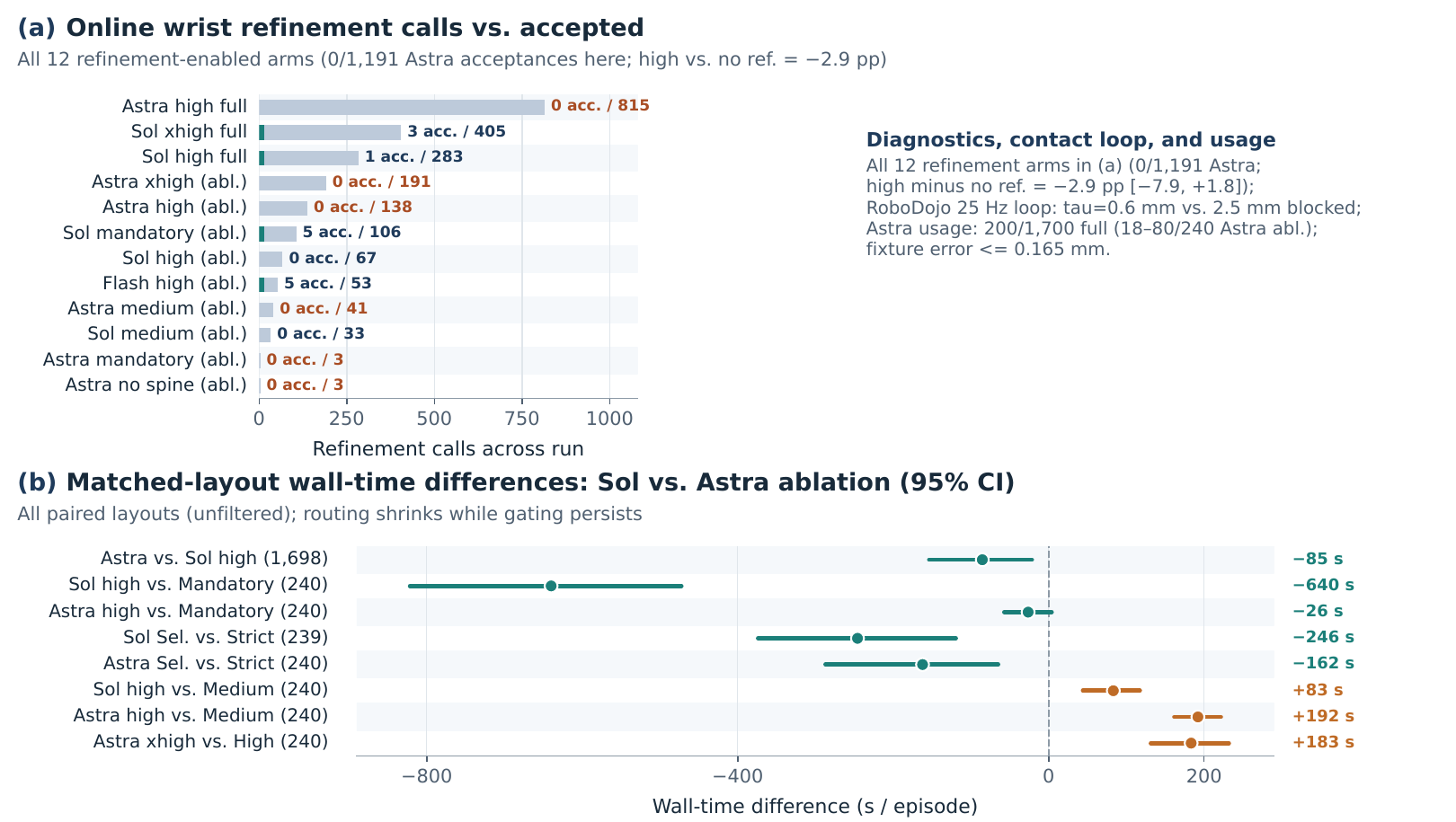}
\caption{\textbf{Operational diagnostics on RoboDojo.} (a)~Online wrist-refinement invocations vs.\ acceptances across all 12 enabled arms (0/1,191 acceptances on Astra under this setup; Astra ablation \code{high} minus \code{no_refinement} $= -2.92$\,pp $[-7.92, +1.82]$). (b)~Unfiltered paired wall-time differences across Sol and Astra ablation (95\% cluster CI).}
\label{fig:physics}
\end{figure}

In closed-loop simulation, the conservative consistency gates act as a fail-safe guard against corrupting control with low-confidence triangulation: despite $\le$\WristMaxError\,mm synthetic accuracy (and nonzero online acceptances on Sol: \ObsHAccepted/\ObsHInvoked{}, \ObsXAccepted/\ObsXInvoked{}, and 5/106; Appendix~\ref{app:cost}), all Astra calls safely fall back to the coarse target (0/815 accepted in the 1,700-episode run; 0/1,191 across all six enabled Astra runs; Astra ablation \code{high} minus \code{no_refinement} $= -2.92$\,pp $[-7.92, +1.82]$, $p=0.382$; Figure~\ref{fig:physics}a), quantifying the gap between unoccluded geometric accuracy and closed-loop activation; because \code{refinement_summary()} omits per-call reasons with zero \code{serve.jsonl} files, only 77 stdout cells (all \code{confidence=0.0}; 13/13 untruncated \code{fallback_insufficient_views} from occlusion) remain. RoboDojo's 25\,Hz contact loop runs at $\tau_{\rm touch}=\RoboThreshold$\,mm vs.\ \RoboBlocked\,mm blocked displacement (cross-simulator calibration deferred). For wall-time and steps, Astra saves 85.2\,s/ep ($[-153.6, -21.4]$) and 57.8 steps over Sol \code{high} full (Table~\ref{tab:resources}); Astra ablation timing tracks routing ($-26.3$\,s/ep) vs.\ gating ($-162.1$\,s/ep) under censored tokens (200/1,700 full; 18--80/240 Astra ablation; Table~\ref{tab:usage}).

\paragraph{Cross-generation interactions, stress tests, repeatability, and Flash.}
\label{sec:effort}
We evaluate four-way interactions over shared layouts $I$,
\begin{equation}
 I(p,q)=\frac{100}{|I|}\Sum_{i\in I}\big[(Y_{A,p}(i)-Y_{A,q}(i))-(Y_{S,p}(i)-Y_{S,q}(i))\big],
 \label{eq:interaction}
\end{equation}
aligning Figure~\ref{fig:route}b with Table~\ref{tab:planc_interactions}. Across Holm-7 and Holm-12, only routing ($-27.08$\,pp, Holm-12 \PThreeHolmTwelveRoute{}), \code{xhigh} minus \code{high} ($+10.83$\,pp, \PThreeHolmTwelveXhigh{}), and bundled \code{high} minus \code{no_servo} ($-14.58$\,pp, \PThreeHolmTwelveServo{}; shrinking to $-9.21$\,pp $[-21.15, +2.61]$ under dual-full anchors; $n=239$, cf.\ $-10.04$\,pp under the Astra-only \cname{A\_full} anchor in Table~\ref{tab:planc_interactions}) stay below 0.05; strict-verified $n=220$ preserves routing (\PThreeDoneRoute{} \PThreeDoneRouteCI{}) and gating (\PThreeDoneGate{} \PThreeDoneGateCI{}). On post-hoc eight-arm $D = I(\text{route}) - I(\text{sel.\ vs.\ strict}) = -25.94$\,pp ($[-39.76, -11.47]$, 97.5\% $[-41.70, -9.62]$, flip $p=0.00406$), $D$ spans $[-27.73, -20.59]$\,pp across all 15 anchors ($n=238$) yet yields Holm-21 $= \PThreeDStressHolm$ and Holm-66 $= \PThreeDStressSixtySixHolm$, requiring prospective unseen-layout confirmation. Effort scaling, FRR bounds, Astra ablation repeat sensitivity ($-4.60$\,pp active vs.\ $-1.67$\,pp first-valid across 96/239 overlapped layouts), and DeepSeek v4.1 Flash applicability bounds (6.96\%--10.00\% SR, fixed on 2026-10-17) appear in Appendix~\ref{app:statistics}.

\subsection{Supplementary diagnostic: terminal completion claims}
\label{sec:finish}
As a post-hoc audit of episode-end logging across the 1,698 Astra-vs.-Sol pairs, Astra's +20.91\,pp gain stems almost entirely from non-claim failures dropping (\OtherFailureH{} to \OtherFailureA{}), while failed-with-claim runs $M=(1-Y)C^{\mathrm{obs}}$ stay essentially flat (\ConflictH{} to \ConflictA{}; \ConflictDelta{}\,pp \ConflictCI{}). Because immediate evaluator port closure (\code{action_port_closed}) ends \FinishPassClosed/\ObsAstraSolved{} (99.3\%) Astra successes, naive claim precision over explicit stops is censored (10.1\% observed, 11/109; \PThreeFixedYPrecBounds{} fixed-$Y$ logical bounds). Furthermore, our closed 44-clip paired blind terminal-window audit (first author plus offline same-family VLM) detects 8/8 declared failures yet returns 0/16 \code{rework} calls on sampled conflicts, motivating deferral of passive 3.84\,s pre-finish rechecks. Full partition equations, same-episode $(Y,C^{\mathrm{obs}},E)$ witness pairs, the four-rule logging contract, cohort availability (Table~\ref{tab:availability}), Figure~\ref{fig:finish}, and Tables~\ref{tab:transitions}--\ref{tab:r3_summary} appear in Appendices~\ref{app:finish}--\ref{app:r3_audit}.

\section{Related work}
\label{sec:related}
\paragraph{Action representations and generalist policies.}
Visuomotor policies learn action sequences via chunking or diffusion \citep{zhao2023act,chi2023diffusion} over voxel, multi-view, or point-cloud embeddings \citep{shridhar2022peract,goyal2023rvt,goyal2024rvt2,ze2024dp3}, scaling across tasks and embodiments via generalist architectures and large demonstration datasets \citep{brohan2023rt1,zitkovich2023rt2,ghosh2024octo,kim2024openvla,openx2023,khazatsky2024droid}. Recent work refines action tokenization, spatial grounding, flow matching, and hierarchical multi-rate execution \citep{pertsch2025fast,qu2025spatialvla,liu2025rdt,black2025pi0,gemini2025robotics,nvidia2025groot,shi2025hirobot}. World and video models further predict action outcomes \citep{hu2025vpp,cen2026worldvla,zhu2025uwm} or synthesize policy supervision \citep{jang2025dreamgen,liao2026genie} and directly fine-tune video models into policies \citep{kim2026cosmos}. We do not evaluate contemporary VLA policies on matched layouts; our focus is complementary, examining an instrumented runtime that exposes custody evidence and audits terminal claims against external success.

\paragraph{Programmatic manipulation and harness studies.}
Language-guided skill selection and closed-loop replanning \citep{ahn2022saycan,huang2022inner} evolved into programmatic composition of visual queries and spatial constraints \citep{suris2023vipergpt,huang2023voxposer,nasiriany2024pivot,liang2023cap,singh2023progprompt,huang2024rekep}. Recent studies evaluate robot-use coding and foundation agents across structured motion targets, action interfaces, sparse keyposes, and observation restrictions \citep{zhang2026astra,sensenova2026rsi,isola2026rua,fu2026capx,jia2026agentpolicy,si2026pyruale,chen2026show,li2026solve,lai2026xharness,wu2026emboharness,chen2026ruibench,chu2026openrua}, alongside universal coding harnesses \citep{gao2026hexashell} and closed-source frontier evaluations on RoboDojo \citep{anthropicfable52}. Our \cname{Basic composed} arm is a local ablation baseline without spine, servo, or refinement, and is distinct from published interactive token-saving code-execution frameworks \citep{si2026pyruale}. Official RoboDojo Agent Track entries \citep{robodojoagenttrack} differ in model versions, rules (including starred exceptions), seed verification, and protocols; we avoid cross-protocol rankings.

\paragraph{Runtime verification, monitors, and progress auditing.}
Runtime contract checking and execution monitors have recently been adapted to embodied agents. Auriga combines trajectory previews, evidence checks, and online recovery \citep{wang2026auriga} across five RoboDojo dimensions and three seeds (Table~\ref{tab:external}); JustRUA runs controlled interface studies on GPT-6 alongside independent model-assisted video review (with manual auditing of code usage) \citep{wang2026justrua}; OpenCaP audits what aggregate code-as-policy success rates hide \citep{pakdamansavoji2026opencap}; and SCAR, ANCHOR, and RegHarness enforce stage contracts, executive monitors, or step-commitment and skill-persistence rules \citep{rao2026scar,tharmasanthiran2026anchor,liu2026regharness}. Dynamic-world memory benchmarks quantify state drift while models deliberate \citep{zhang2026robolivemem}, and spatial perception harnesses augment observability under changing viewpoints \citep{wang2026spatialharness,li2026k1}. Most closely related to our claim-audit findings, RUIBench \citep{chen2026ruibench} identifies a verification gap (``illusory completion,'' with 82.1\%/70.9\% of failed Claude Code/Codex runs declaring success and fresh terminal-frame judges catching 70.2\%/80.9\%), while \citet{zhu2026selfreport} isolate self-report leakage in GUI-agent completion judging via report isolation. On simulation benchmarks, SimAudit \citep{song2026simaudit} documents success-checker bugs with silent failures predominating on RoboDojo and SimuGuard \citep{zhou2026simuguard} audits contact artifacts. Building on this line, LongRua-Mech embeds typed custody, decoupled three-valued release admission, optional transfer routing, and 25\,Hz contact servoing directly into a RoboDojo Agent Track runtime, complemented by a supplementary matched-layout audit of external outcomes ($Y$), completion claims ($C^{\mathrm{obs}}$), and host evidence ($E$) in Appendix~\ref{app:finish}.

\paragraph{Cross-episode reuse vs.\ single-episode resets.}
Code generation has also been applied to reward synthesis, open-ended skill libraries, and cross-episode self-improvement \citep{ma2024eureka,wang2023voyager,zhang2026kard,yu2026robodoctor,wang2026unicraft,chen2026gap,ding2026zetta,lu2026aspire,xiao2026enpire}. Resetting namespaces, perception caches, and custody ledgers each episode excludes cross-episode practice and isolates within-episode tradeoffs.

\paragraph{Planner orchestration, compliance, and perception backends.}
Complementary lines orchestrate learned skills, compact distilled policies, open-weight harnesses, RL post-training, and asynchronous brain--cerebellum control \citep{zhang2026harnessvla,chen2026volo,liu2026guava,yuan2026unirobotagent,fan2026captain,guo2026fastrua,tang2026pear,zhou2026rea,stiefel2026resoar}. Classical work on compliance, fine motion, impedance control, and collision residuals \citep{mason1981compliance,whitney1982assembly,lozanoperez1984fine,hogan1985impedance,deluca2006collision,haddadin2017collisions} underpins our local 25\,Hz residual contact loop, alongside modern motion planning \citep{garrett2021tamp,sundaralingam2023curobo} and recent VLM contact-rich harnesses \citep{contactharness2026}, while active perception \citep{bajcsy1988active} and foundation vision models \citep{kirillov2023sam,ravi2024sam2,carion2025sam3,lin2025da3} supply candidate detections. Extending beyond RoboDojo to LIBERO, RoboCasa, or RoboTwin \citep{liu2023libero,nasiriany2024robocasa,chen2025robotwin} remains future work requiring multi-simulator suites and per-backend calibration of lag, segmentation, and contact thresholds.

\section{Limitations and conclusion}
\label{sec:conclusion}
\subsection{Limitations and scope boundaries}
\label{sec:limitations}
Our conclusions are bounded by seven constraints:
\begin{enumerate}
    \item \textbf{Closed planners and batch confounding}: Full Sol and Astra use closed models across separate periods; without Astra \cname{Basic composed} (11 Astra ablation arms), runtime share of +20.91\,pp and toolkit interactions remain unidentifiable. Sol lacks \code{no_spine}/\code{no_refinement}; \code{no_servo} bundles prompts and refinement.
    \item \textbf{Post-hoc primary selection and single seed}: Selecting Astra \code{high} after inspecting outcomes across one RoboDojo seed and the four Agent Track dimensions (Open is not evaluated on this track), plus Sol \code{xhigh} slice reuse, precludes multi-seed variance estimation.
    \item \textbf{Ablation coverage and statistical power}: The 240-episode slice spans 20/34 base tasks (+3.70--5.37\,pp full-run advantage; $\sim$9.8\,pp unclustered two-arm MDE at 80\% power), never proving equivalence; eight-arm $D$ (Holm-21 $p=\PThreeDStressHolm$) requires prospective unseen-layout confirmation.
    \item \textbf{Provenance, outage overlaps, and linkage asymmetry}: Provenance audits cover all 27 manifests, \PThreeAttemptsTotal{} archive rows, 426/426 receipts, \PThreeNoSpineDistinctHashes{} \code{no_spine} prompt digests (cross-task prefixes not locally re-hashed), and first-valid sensitivity across \PThreeRTwoWritten{} written / \PThreeRTwoClosed{} closed overlaps (Table~\ref{tab:first_valid}). However, the logged \cname{Basic composed} exclusion (01:40\,UTC) conflicts with schedule wave-2 launch (17:18:52\,UTC), two 10/10 metadata-incomplete ledgers remain, Sol/Flash use 240\,s clock matching, and 7 ablation arms omit per-episode custody and 273 \code{finished} payloads. Additionally, the Astra ablation included one exploratory effect-inspected look at 890 sealed verified-complete episodes (905 written)---deviating from progress/integrity-only monitoring with no stopping, schedule change, or selective rerun---plus snapshots at 1,520 and 1,560 sealed episodes (Appendices~\ref{app:boundary}--\ref{app:statistics}).
    \item \textbf{Terminal-window audit, deferred recheck, and counterfactuals}: Blind openings, provisional verdicts, and custody markers measure \emph{missing evidence}, not drops. The closed terminal-window audit pairs one blinded author-auditor (first author) and one offline VLM across 9 variants (excluding \code{play_Xylophone}; sequential carryover; Round~2 had an HTTP~413 clean restart plus initial filename-only listing; Appendix~\ref{app:r3_audit}); it measures human--VLM consistency rather than dual-human reliability or drop rates, keeps pre-finish rechecks deferred, and leaves counterfactual release/block branching open.
    \item \textbf{Uncalibrated SAM~3 perception and single-simulator scope}: 2D/3D occlusion bounds are unmeasured, evaluation covers RoboDojo-Sim only (multi-simulator suites deferred), and physical hardware is untested.
    \item \textbf{Censored token completeness and logging drops}: Token flags are complete in only 200/1,700 Astra full runs (11/1,482 [0.7\%] passes vs.\ 189/218 failures) and 18--80/240 ablation runs without pricing; \code{refinement_summary()} omits per-call reasons (0 \code{serve.jsonl} files).
\end{enumerate}

\subsection{Conclusion}
We presented LongRua-Mech, a training-free, contract-governed robot-use agent runtime built on explicit separation between programmatic policy agency above and deterministic physical accountability below. Across the four-dimension RoboDojo-Sim Agent Track (1,700 episodes, single seed; Open not evaluated on this track), GPT-6.3 Astra \code{high} achieves \PrimaryScore{} Score / \PrimarySR\% equal-dimension SR (\ObsAstraSR\% pooled; pending official verification in \code{XPolicyLab\#292}). Matched ablations confirm that compositional execution outperforms minimal stepwise control by \PairBareDelta{}\,pp (Sol) and $+19.25$\,pp (Astra); on Sol, the full runtime further adds \PairComposedDelta{}\,pp over \cname{Basic composed}, \PairRouteDelta{}\,pp from optional over mandatory routing, and \PairBundleDelta{}\,pp over bundled \code{no_servo}; decoupling \code{selective} from \code{strict} admission recovers $+12.55$\,pp (Sol) and $+11.30$\,pp (Astra) alongside quantified blind-opening exposure; and clean-room fixtures verify 200/200 blind-release refusal and $\le$\WristMaxError\,mm refinement accuracy. Across generations, Astra preserves strong compositional gains over stepwise execution while selectively bypassing optional templates and relying on conservative fail-safe refinement fallback (0/815 full-run, 0/1,191 total Astra acceptances; individual toggles lie within the ablation MDE, subject to separate-period attribution limits). A supplementary episode-end audit (Appendices~\ref{app:finish}--\ref{app:r3_audit}) shows 99.3\% port-closure censoring separating explicit claims from external success and 0/16 \code{rework} calls in a 44-clip paired blind terminal audit, deferring passive 3.84\,s rechecks. Together, LongRua-Mech provides an Agent Track-compliant baseline audited across \PThreePrimaryTotal{} primary episodes and four internal RoboDojo cohorts.

\paragraph{Open hypotheses for subsequent study.}
Three empirical hypotheses remain open beyond the current freeze: (\textbf{H1}) whether pre-finish visual re-checks on explicit claims improve external task success under matched episode budgets counting damaged-pass regressions and extra calls; (\textbf{H2}) whether stricter preflight admission reduces physical object drops and quantifies false vetoes under same-state counterfactual release/block branching; and (\textbf{H3}) whether cross-generation differences in routing sensitivity, fallback patterns, and admission tradeoffs persist once service-period confounds, baseline mechanism activation, and RoboDojo success-checker artifacts are separated across independent model families and physical platforms.

\begingroup\small\raggedright
\setlength{\bibsep}{3pt plus 1pt minus 1pt}
\bibliographystyle{unsrtnat}
\bibliography{references}
\endgroup
\clearpage
\appendix
\section{Observation and execution contract}
\label{app:boundary}
Public task instructions and physical observations travel on disjoint wire channels. Table~\ref{tab:allowlist} lists every path accepted by the recursive allowlist; nested extra keys inside an approved parent object are dropped. Upstream inputs can still encode task hints within authorized strings or RGB frames, and Proposition~\ref{prop:noninterference} holds conditional on those authorized bytes remaining fixed.

Write the initial prompt as $b_\kappa\Vert \delta\Vert d$, where $b_\kappa$ is the static prefix and $\delta$ is the instruction delimiter (changing tools legitimately changes $b_\kappa$). Following information-flow noninterference \citep{goguen1982security,dennis1966capabilities}, the proposition below states a conditional contract property under declared data-flow hypotheses rather than an empirical law.

\begin{proposition}[Conditional metadata noninterference]
\label{prop:noninterference}
Suppose both adapters apply the same idempotent projection $\Pi$, the serializer $S_\kappa$ is deterministic, and context construction reads only $\Pi(w_t)$, configuration $\kappa$, and local state $m_t$. Given two runs with identical instruction, authorized observation, and receipt bytes, configuration, visible history, and local state, changing only excluded metadata $\xi_t$ preserves every byte of $u_t$ and, under a fixed sampling kernel $K_\theta$, induces identical conditional laws for the next cell $c_t$.
\end{proposition}
\noindent\emph{Proof.} At each leaf, $\Pi$ drops excluded keys or copies identical values, so structural induction gives $\Pi(w_t)=\Pi(w'_t)$ and idempotence preserves equality at the policy adapter. Deterministic $S_\kappa$ produces identical $u_t$, inducing identical $K_\theta(\cdot\mid u_t)$ distributions across equal visible histories. \fbox{\rule{0pt}{0.7ex}\hspace{0.6ex}}

\noindent\emph{Contract limits.} An instruction $d$ may name the task, RGB frames reveal the scene, and step limits hint at task family; identical conditional laws still permit stochastic divergence, and static-prefix SHA-256 hashes cannot alone rule out timing side channels, native bugs, or upstream provider changes.

\begin{appendixtable}
\caption{\textbf{Observation fields accepted by the projection.} Side refers to the active arm and camera refers to the head or a wrist.}
\scriptsize
\label{tab:allowlist}
\begin{tabular}{@{}L{0.49\textwidth} L{0.47\textwidth}@{}}
\toprule
Wire path & Accepted content\\
\midrule
\code{extra_info.detailed_instruction} & Official Detail Description string (non-string maps to empty string).\\
\code{state.<side>_arm_joint_state} & Six finite numeric joint angles.\\
\code{state.<side>_ee_joint_state} & One or two finite gripper joint values.\\
\code{state.<side>_ee_pose}, \code{state.<side>_tcp_pose}, \code{state.<side>_delta_ee_pose} & Seven finite numeric pose values per field.\\
\code{vision.<camera>.color} & Valid PNG/JPEG bytes, 1D \code{uint8} buffer, or nonempty $H \times W \times 3$ \code{uint8} RGB array.\\
\code{vision.<camera>.shape} & Positive integer height and width (optionally 3 channels).\\
\code{vision.<camera>.intrinsic_matrix} & Finite $3 \times 3$ camera intrinsic matrix.\\
\code{vision.<camera>.extrinsic_matrix}, \code{vision.<camera>.extrinsics_matrix} & Finite $4 \times 4$ camera-to-world extrinsic matrix.\\
\code{additional_info.longmech.step}, \code{additional_info.longmech.step_limit} & Nonnegative action-step receipts. The adapter forwards the step limit from the upstream evaluator when present. The policy runtime has no per-task step-limit table.\\
\code{additional_info.longmech.pictures_behind} & Integer 0 or 1 indicating wrist-frame capture lag.\\
\bottomrule
\end{tabular}
\end{appendixtable}

\paragraph{Prefix comparison and configuration provenance.}
{\raggedright For runs recording a prompt digest, the exporter verifies it against the full serialized prompt, splits at the detailed-instruction delimiter, and hashes the preceding static prefix. Across all 27 staged deployment manifests (including unexecuted candidate configurations alongside active frozen and Astra ablation deployments), upstream provenance manifests (\code{r2_deployments.json}, \code{r2_guard_arm_diff.json}) report a single shared runtime container image and frozen SAM~3 checkpoint SHA-256 \code{9999e234...}; raw remote trees and full \code{prompt.txt} corpora are not bundled locally, so local checks verify the exported SHA-256 summaries and linked \code{prompt_sha256_counts}. Within those upstream tree audits: (i) \code{sol_high}, \code{sol_high_full}, and \code{gpt_6_3_astra_high_full} share static prefix \code{8d314598...} and core runtime \code{5f7042e039b7} (Astra differs in \code{src/longmech/} solely by registering \code{gpt-6.3-astra} in \code{runtime/freeze.py}); (ii) \code{strict}, \code{selective}, and \code{advisory} share static prefix \code{ce5b9a16...}, \code{enable_refinement=False}, \code{spine_policy=preconditioned}, and \code{enable_servo_tools=True}, with byte-identical \code{src/longmech/} (\code{36d1ff70c022}) between \code{strict} and \code{advisory}; and (iii) \code{selective} modifies only six runtime files (\code{guards.py}, \code{engine.py}, \code{freeze.py}, \code{native.py}, \code{spine.py}, \code{servo.py}) to introduce \code{PlacementGuard.blocks(status)} (\code{block_provisional=False} under \code{LONGMECH_GUARD_MODE=refused_only}), leaving prompts, perception, planning, servo physics, and budgets byte-identical (sharing \code{e4ec979b105f} with the Astra ablation guard tree). In legacy Sol exports, \code{episode_record.json["config"]} serialized only the 14 fields of \code{AgentConfig} (\code{runtime/engine.py:249,287}), omitting environment-pinned switches (\code{LONGMECH_GUARD_MODE}, \code{LONGMECH_ADVISORY_GUARDS}) declared under \code{freeze.pinned_env} in staged \code{deploy.yml} files. Within the Astra ablation suite, upstream delimiter splits match \code{high}/\code{medium}/\code{xhigh}/\code{no_refinement} (\code{8d314598...}) and \code{strict}/\code{selective}/\code{advisory} (\code{ce5b9a16...}); across \code{no_spine}, full serialized prompts embed task instructions and yield \PThreeNoSpineDistinctHashes{} distinct SHA-256 digests across 239 linked \code{episode_record}s (with \code{build_tower} digest \code{a59ef4eb...} matching all \PThreeNoSpineBTLinked{} linked layouts plus 1 archived disk \code{prompt.txt} for layout~1 [39,933 bytes], whereas cross-task common-prefix parity for \code{no_spine} is not locally re-hashed from standalone prompt files).\par}

\paragraph{Configuration map and reproduction boundary.}
\code{High}, \code{medium}, and \code{xhigh} enable optional routing, servo tools, and wrist refinement with \code{host_guards=False}. \code{Mandatory} switches \code{spine_policy} to \code{strict}. \code{Strict}, \code{selective}, and \code{advisory} retain optional routing and servo tools, disable refinement, and activate the guard interface; only the first two enforce vetoes. \cname{No servo} disables servo tools and refinement; \cname{Basic composed} removes all three aids in an alternate adapter while allowing Python composition, whereas \cname{Basic stepwise} enforces stepwise execution. Native runs configure on-demand images, 100-turn cap, 5,400\,s budget, and 8,192 output tokens, subject to evaluator port closure. The offline manuscript build reads sanitized artifacts via \code{scripts/phase3_analysis.py} without network or simulator execution.

\paragraph{Data, code availability, and provenance.}
{\raggedright The \code{LongRua-Mech} runtime code is publicly available at \url{https://github.com/LongShine-AI-Research/LongRua-Mech} (pinned evaluation tag \code{freeze/freeze08-astra63-20261215}, commit \code{872e05a}), and the corresponding RoboDojo Agent Track adapter is queued for official verification at \href{https://github.com/XPolicyLab/XPolicyLab/pull/292}{\code{XPolicyLab\#292}}. The minimal 18-file arXiv source package contains only the manuscript, figures, and generated tables required to build this report; the manuscript repository, analysis scripts, the six-file \code{selective} ablation patch (\code{e4ec979b105f}, not included in commit \code{872e05a}), underlying raw episode logs, and the four locked terminal-audit response files (\code{data/r3_locked_submissions/}) remain in the authors' local private archive. Tables~\ref{tab:r3_consistency} and~\ref{tab:r3_integrity} report the terminal-audit scoring variants and SHA-256 file digests, while the 44-clip per-clip matrix is omitted here for brevity and retained in the same archive alongside the raw CSVs. For module-level provenance, \code{LongRua-Mech} implements its evidence layer, mechanisms, runtime sandbox, and evaluation control plane independently, drawing early interface inspiration from prior robot coding-agent harnesses \citep{si2026pyruale,gao2026hexashell,zhang2026harnessvla} and adapting five low-level ARX-X5 kinematics, camera-projection, and primitive-wrapper utilities (\code{kinematics.py}, \code{sight.py}, \code{sam3_local.py}, \code{tools.py}, \code{robot.py}) under Apache-2.0 \citep{si2026pyruale}, while adapting \code{operating_manual.md} and the spine prompt directive from generic upstream RoboDojo RGB-guide and harness-manifest conventions; the complete module-by-module inventory is maintained in \code{PROVENANCE.md} in the code repository.\par}

\section{Outcome provenance, sensitivity, and gate exposure}
\label{app:statistics}
Frozen snapshot extraction completed at \CaptureTime{}\,UTC on \CaptureDate{}. The extended provenance archive (\code{r2_attempts.jsonl}, \PThreeAttemptsTotal{} rows) combines \PThreeAttemptsFrozen{} scheduler journal rows (\PThreeAttemptsJournalFrozen{} frozen + \PThreeAttemptsJournalPlanC{} Astra ablation through 2026-12-15 15:25:14\,UTC) with \PThreeAttemptsPlanC{} Astra ablation dispatch records [\PThreePlanCDispatchStarts{} start, \PThreePlanCDispatchEnds{} end] through 2026-12-16 04:25:55\,UTC, prior to the 04:36:43\,UTC seal. Across the full campaign, \PThreePlanCJournalQuarantines{} journal quarantines (through 15:25:14\,UTC) and \PThreePlanCQuarantines{} archived quarantine markers (14 planned reboots, 8 policy false positives, 2 transient HTTP~429 API errors, 1 simulator glibc abort) all recovered in place (0 active, 0 rescores; post-exclusion 11-arm slot means 5.83--6.38). Because the \cname{Basic composed} exclusion timestamp (2026-12-15 01:40\,UTC) postdates wave-2 launch (2026-12-14 17:18:52\,UTC; 106 retained jobs across 10 waves launched by 01:40\,UTC), its exact decision moment is not locally certified. (Archived manifests use legacy labels \cname{Plan C} for the Astra ablation suite, \cname{R2}/\cname{R3} for provenance and terminal-audit exports, \cname{DONE}/\cname{VERIFY\_BLOCKED} for verified-complete/metadata-incomplete job states, and \cname{Block-1}/\cname{Block-2} for schedule waves~1--2.)

Among \PThreeRegisteredLedgers{} SHA-256-registered frozen ledgers (\PThreeFrozenWritten{} written episodes), \PThreeClosedLedgers{} closed ledgers (\PThreeClosedEps{} closed episodes) pass integrity checks (Table~\ref{tab:inventory}), matching \VideoCount{} tri-view videos (pixel review is restricted to Appendix~\ref{app:r3_audit}). One incomplete Flash \code{strict} sorting ledger (6/10 written failures) is excluded from closed denominators, giving a 16--20/240 (6.67\%--8.33\%) cohort bound. Sol and Flash use 240\,s monotone clock matching; Astra \code{full} has 1,700 direct IDs. Seven frozen arms and all 11 Astra ablation arms have zero archived reruns; eight earlier arms hold \PThreeRTwoWritten{} valid (\cname{calls > 0}) written overlaps (\PThreeRTwoClosed{} closed), 16 zero-call tails, and 3 archive-only runs (Table~\ref{tab:first_valid}). The Astra ablation suite scheduled 12 arms (288 jobs) and excluded \cname{Basic composed} (24 jobs), leaving 11 arms and 264 jobs (three mid-campaign snapshots: 890 sealed verified-complete episodes [905 written; exploratory effect-inspected, deviating from progress/integrity-only monitoring with no stopping, arm change, or selective rerun], plus 1,520 [152 verified-complete, study-design check] and 1,560 [156 verified-complete, audit checkpoint] sealed episodes with no stopping, schedule change, or selective rerun---logs do not separately record whether outcome rates were inspected on those latter two snapshots---plus the 120-episode wave-1 pilot and 2,630-episode tail recovery; 11/11 matching \code{[0,1,2,3,5,6,7,9,10,11]} on \code{imitate_sorting_sequence}; 262 verified-complete, \PThreePlanCWritten{} written, \PThreePlanCDone{} strict-verified; Tables~\ref{tab:planc_arms}--\ref{tab:planc_interactions}) beside two retained 10/10-scored metadata-incomplete exceptions: \code{b03_no_spine} (\code{build_tower} L1 timeout omitting ID and stop reason, kept as $Y=0$) and \code{b20_vanilla} (\code{press_by_number} replacing L4 with L10, leaving 239 11-arm pairs and 220 strict-verified pairs).

\begin{appendixtable}
\caption{\textbf{Coverage and marginal estimates across all 16 archived arm records.} Jobs gives closed over scheduled ledgers; Written includes the partial Flash strict ledger. \code{xhigh} slice reuses full Sol \code{xhigh} outcomes.}
\label{tab:inventory}
\scriptsize\setlength{\tabcolsep}{1.3pt}
\FreezeInventory
\end{appendixtable}

\begin{appendixtable}
\caption{\textbf{Astra} \code{high} \textbf{vs.\ Sol} \code{high} \textbf{full on shared layouts.} A and H count successes on identical $(\text{ledger},\text{layout})$ pairs.}
\label{tab:models}
\scriptsize\setlength{\tabcolsep}{2pt}
\FreezeStrataTable
\end{appendixtable}

\paragraph{Pair construction, cluster intervals, and sensitivity tests.}
Pairs intersect $(\text{ledger},\text{actual layout ID})$ before checking discordance ($W$, $L$, $D=W+L$). Exact two-sided McNemar $p$-values use $\min\{1,2\Pr(B\le\min(W,L))\}$, $B\sim\operatorname{Binomial}(D,1/2)$; we omit signed-rank tests \citep{wilcoxon1945individual} because our estimand is mean difference under score ties. Base-task cluster bootstrap intervals (20,000 draws, seed 20261214) bind standard and randomized variants. Table~\ref{tab:sensitivity} pairs the 18-contrast McNemar--Holm family (Table~\ref{tab:paired}) with discrete cluster sign-flip Holm checks, leave-one-cluster-out (LOO) ranges, and equal-weight checks.

\begin{appendixtable}
\caption{\textbf{Sensitivity, subset composition, and power diagnostics.} Sign-flip Holm uses discrete convolution across the 18-contrast family. Selected vs.\ unselected compares the 24 ablation ledgers ($n=1{,}000$) against 22 remaining ledgers ($n=700$).}
\label{tab:sensitivity}
\scriptsize\setlength{\tabcolsep}{2pt}
\begin{tabular*}{\linewidth}{@{\extracolsep{\fill}}lrrrrrr@{}}
\toprule
Contrast / Diagnostic & Pairs & $\Delta$ SR & Equal-dim & Equal-base & LOO range & Cluster sign-flip Holm \\
\midrule
Astra \code{high} $-$ Sol \code{high} full & 1698 & +20.91 & +19.21 & +20.91 & $[19.60, 22.21]$ & $1.72\times 10^{-5}$ \\
Sol \code{high} $-$ Mandatory & 240 & +25.83 & +24.38 & +26.00 & $[24.35, 29.09]$ & 0.0020 \\
Selective $-$ Strict & 239 & +12.55 & +12.57 & +13.06 & $[10.92, 13.70]$ & 0.0159 \\
Advisory $-$ Strict & 239 & +19.67 & +17.92 & +18.83 & $[17.81, 21.74]$ & 0.0120 \\
High $-$ Basic stepwise & 239 & +30.54 & +31.15 & +29.42 & $[25.57, 33.79]$ & 0.0043 \\
High $-$ Basic composed & 239 & +10.88 & +10.03 & +10.03 & $[9.17, 12.23]$ & 0.1155 \\
High $-$ No servo & 240 & +12.50 & +12.19 & +12.50 & $[10.87, 13.64]$ & 0.0718 \\
Advisory $-$ No servo & 239 & +10.88 & +8.37 & +8.94 & $[8.68, 13.10]$ & 0.3647 \\
High abl.\ $-$ High full (repeat) & 240 & +0.83 & -- & -- & $[-0.87, 2.73]$ & -- \\
\midrule
\multicolumn{7}{@{}l}{\emph{Cohort selection \& descriptive geometry:} Selected vs.\ unselected full SR: Astra 88.70\% vs.\ 85.00\%; Sol high 68.30\% vs.\ 63.43\%;}\\
\multicolumn{7}{@{}l}{Sol xhigh 70.80\% vs.\ 65.43\%. Control batch on \SharedControlN{} common layouts: Astra \SharedAstra{}, Sol high full \SharedHighFull{}, Sol high abl.\ \SharedHigh{}.}\\
\multicolumn{7}{@{}l}{Sol High $-$ Mand.\ by launcher list: rigid (110 pairs) +21.82 $[12.73, 30.91]$; other (130) +29.23 $[13.85, 42.50]$; diff +7.41 $[-10.49, 23.94]$.}\\
\multicolumn{7}{@{}l}{80\% power MDE ($\alpha=0.05$, $q\approx 0.29$): 9.81\,pp at $n=239$ ($n\approx 2{,}556$ pairs for 3\,pp).}\\
\bottomrule
\end{tabular*}
\end{appendixtable}

\begin{appendixtable}
\caption{\textbf{Layout-matched paired contrasts (18-contrast Holm family).} W/L count discordant wins/losses. $\Delta$ SR is in percentage points. Starred rows exclude the incomplete 6/10 Flash strict ledger ($n=230$ closed pairs; cohort bound 16--20/240).}
\label{tab:paired}
\scriptsize\setlength{\tabcolsep}{1pt}
\FreezePairedTable
\end{appendixtable}

\begin{appendixtable}
\caption{\textbf{Opening and preflight audit across instrumented arms.} R denotes measured refusal and U provisional verdict. Dashes indicate unmeasured opening instrumentation.}
\label{tab:guard}
\scriptsize\setlength{\tabcolsep}{1.3pt}
\FreezeGuardAnatomyTable
\end{appendixtable}

\begin{appendixtable}
\caption{\textbf{Matched six-arm guard exposure ($n=238$ common Sol and Astra ablation episodes).} Columns 2--7 use the exact shared 238 layouts; final column uses all 240 linked episodes/arm. At $n=239$, \code{selective} minus \code{strict}: SR $+12.55$ vs.\ $+11.30$\,pp (DiD $-1.26$\,pp, 95\% CI $[-12.59, +10.00]$), blind ep $+56.49$ vs.\ $+58.58$\,pp (DiD $+2.09$\,pp, 95\% CI $[-3.37, +7.23]$). Astra preflights: 159 / 33 / 0; Astra \code{advisory}: 267 \code{pass}(obs=1), 662 \code{prov.}(obs=0), 140 \code{refused}(obs=1), 48 \code{refused}(obs=0).}
\label{tab:gate238}
\scriptsize\setlength{\tabcolsep}{2pt}
\begin{tabular*}{\linewidth}{@{\extracolsep{\fill}}lrrrrrrr@{}}
\toprule
Policy ($n=238$ common) & Solved & SR (\%) & $\ge 1$ blind ep & Blind ep (\%) & $\ge 1$ refused ep & 0-opening ep & Applied / checks (240) \\
\midrule
Sol strict (\code{guards_only}) & 114 & 47.90 & 0 & 0.00 & 0 & 93 & 665 / 1,653 \\
Sol selective (\code{refused_only}) & 145 & 60.92 & 135 & 56.72 & 0 & 77 & 923 / 1,160 \\
Sol advisory (\code{advisory}) & 161 & 67.65 & 141 & 59.24 & 96 & 77 & 1,101 / 1,101 \\
\midrule
Astra strict (\code{guards_only}) & 177 & 74.37 & 0 & 0.00 & 0 & 97 & 689 / 1,605 \\
Astra selective (\code{refused_only}) & 204 & 85.71 & 140 & 58.82 & 0 & 77 & 1,031 / 1,183 \\
Astra advisory (\code{advisory}) & 213 & 89.50 & 136 & 57.14 & 84 & 69 & 1,117 / 1,117 \\
\bottomrule
\end{tabular*}
\end{appendixtable}

\begin{appendixtable}
\caption{\textbf{Layout-level $3\times 3$ joint transition matrix for} \code{selective} \textbf{minus} \code{strict} \textbf{($n=239$ common layouts).} Joint wins (7/239) match the \PThreeStratExpWW{} task-stratified hypergeometric reference ($p=\PThreeStratLeftP$), and \PThreeSolWinsZBZeroChk/24 Sol / \PThreeAstWinsZBZeroChk/10 Astra zero-blind wins have zero opening checks.}
\label{tab:gate_heterogeneity}
\scriptsize\setlength{\tabcolsep}{4pt}
\begin{tabular*}{\linewidth}{@{\extracolsep{\fill}}lrrrr@{}}
\toprule
Sol \textbackslash{} Astra ($n=239$) & Astra wins ($+1$) & Astra ties ($0$) & Astra loses ($-1$) & Sol total \\
\midrule
\PThreeGateHeteroRows
\bottomrule
\end{tabular*}
\end{appendixtable}

\begin{appendixtable}
\caption{\textbf{First-valid-score substitution sensitivity across historical outage archives.} Replaces all \PThreeRTwoWritten{} unique valid (\cname{calls > 0}) archived overlaps across 7,976 written episodes (\PThreeRTwoClosed{} across 7,970 closed) with earliest valid archived outcomes, resetting seed~20261214 independently per contrast. On Astra, \PThreeRTwoAstPrior/211 overlapped runs succeeded prior to archival (\PThreeRTwoAstBoth{} succeeded in both, 19 $1{\to}0$, 30 $0{\to}1$, 13 failed in both, \PThreeRTwoAstActive/211 active, binomial $p=0.152$). Including 16 zero-call outage tails yields Astra 85.88\% pooled and $+19.85$\,pp \PThreeRTwoFirstAnyCI{} vs.\ Sol \code{high} full.}
\label{tab:first_valid}
\scriptsize\setlength{\tabcolsep}{2pt}
\begin{tabular*}{\linewidth}{@{\extracolsep{\fill}}lrrrrr@{}}
\toprule
Metric / Paired contrast & $n$ & Active frozen & First-valid subst. & Shift & Exact McNemar $p$ \\
\midrule
Astra \code{high} full (pooled / 4-dim) & 1700 & 87.18\% / 88.27\% & 86.53\% / 87.67\% & $-0.65$ / $-0.60$\,pp & -- \\
Sol \code{high} full (pooled / 4-dim) & 1700 & 66.29\% / 69.10\% & 66.06\% / 68.85\% & $-0.24$ / $-0.25$\,pp & -- \\
Astra \code{high} $-$ Sol \code{high} full & 1698 & $+20.91$ $[14.07, 28.09]$ & $+20.49$ $[13.66, 27.65]$ & $-0.41$\,pp & $5.19\times 10^{-65}$ \\
Sol \code{high} $-$ Mandatory & 240 & $+25.83$ $[16.36, 34.40]$ & $+25.83$ $[16.36, 34.40]$ & $0.00$\,pp & $9.94\times 10^{-11}$ \\
Sol selective $-$ Strict & 239 & $+12.55$ $[6.43, 19.28]$ & $+10.88$ $[5.24, 17.54]$ & $-1.67$\,pp & $0.00294$ \\
Sol advisory $-$ Strict & 239 & $+19.67$ $[11.40, 27.78]$ & $+18.83$ $[10.44, 27.31]$ & $-0.84$\,pp & $1.41\times 10^{-6}$ \\
Sol \code{high} $-$ No servo & 240 & $+12.50$ $[5.45, 20.00]$ & $+12.92$ $[6.09, 20.00]$ & $+0.42$\,pp & $0.00054$ \\
Sol \code{high} $-$ Advisory & 239 & $+1.67$ $[-4.84, 9.22]$ & $+1.67$ $[-4.84, 9.22]$ & $0.00$\,pp & $0.7343$ \\
\bottomrule
\end{tabular*}
\end{appendixtable}

\begin{appendixtable}
\caption{\textbf{Reader-verifiable same-trajectory $(Y, C^{\mathrm{obs}}, E_{\text{opening}})$ witness pairs and non-redundancy sensitivity.} Top: concrete same-policy, same-task, same-termination layout pairs holding two channels fixed while varying the third. Bottom: counts of varying / multi-layout groups across applied-opening and explicit-\code{finished} sensitivity subsets.}
\label{tab:witnesses}
\scriptsize\setlength{\tabcolsep}{1.8pt}
\begin{tabular*}{\linewidth}{@{\extracolsep{\fill}}L{0.08\linewidth}L{0.25\linewidth}L{0.31\linewidth}L{0.31\linewidth}@{}}
\toprule
Contrast & Fixed (policy, task, stop mode) & Witness layout A & Witness layout B \\
\midrule
\PThreeWitnessPairRows
\bottomrule
\end{tabular*}

\vspace{4pt}
\begin{tabular*}{\linewidth}{@{\extracolsep{\fill}}lrrrr@{}}
\toprule
Sensitivity subset & Episodes & $Y$ varying / multi & $C^{\mathrm{obs}}$ varying / multi & $E_{\text{opening}}$ varying / multi \\
\midrule
\PThreeNonRedRows
\bottomrule
\end{tabular*}
\end{appendixtable}

\begin{appendixtable}
\caption{\textbf{Field coverage in four internal RoboDojo cohorts excluded from witness selection.} Exercised on cohorts omitted from witness selection (\cname{Basic composed} runs an alternate harness loop; the other 7 Astra ablation arms leave per-episode custody and 267 failed + 6 passed \code{finished} payloads unexported). On Flash \code{strict}, \code{cover_blocks} \code{finished} L5 ($Y=0$, 6/6 pass; $-32.9$\,s clock-match lag) vs.\ L8 ($Y=1$, 7/7 pass) forms a partial held-out $Y$-contrast under fixed \code{finished} termination and all-pass $E_{\text{opening}}$ (not a full three-channel $Y$-witness, because $C^{\mathrm{obs}}$ is unexported).}
\label{tab:heldout}
\scriptsize\setlength{\tabcolsep}{1.8pt}
\begin{tabular*}{\linewidth}{@{\extracolsep{\fill}}lrrll@{}}
\toprule
Held-out cohort & Closed/writ.\ (lnk.) & $Y=1$ (PC/int.) & $C^{\mathrm{obs}}$ / termination audit & $E_{\text{custody}}$ / $E_{\text{opening}}$ audit \\
\midrule
\PThreeHeldOutRows
\bottomrule
\end{tabular*}
\end{appendixtable}

\begin{appendixtable}
\caption{\textbf{AST-audited template compliance and single-callsite fallback audit.} Full 240/240 Astra ablation parsing completes 1st-manipulation rates. Astra \code{mandatory_spine} logs \PThreePivAstStaticSites{} static callsites (0.983/ep) vs.\ \PThreePivAstExecCalls{} executed calls (1.117/ep), 0/169 single-callsite episodes inside loops, 11/169 outside-loop multi-helper (90.91\% SR), and \PThreePivAstN/169 single-callsite runs followed by \code{move_to} (\PThreePivAstBefore{} $\to$ \PThreePivAstAfter{} calls, \PThreePivAstRej/\PThreePivAstN{} runtime failures or exceptions, \PThreePivAstZeroSteps{} at zero steps, \PThreePivAstSR\% full-group SR, bounded to \PThreePivAstCondLo\%--\PThreePivAstCondHi\% conditional SR; overall mean \code{move_to} 40.73 across 100\% of runs).}
\label{tab:compliance}
\scriptsize\setlength{\tabcolsep}{1.8pt}\renewcommand{\arraystretch}{1.04}
\begin{tabular*}{\linewidth}{@{\extracolsep{\fill}}lrrrrrr@{}}
\toprule
Arm & Eps (cells) & Ever PnP $n$ & Ever PnP (\%) & 1st manip (\%) & Mean calls & Rigid / Other (\%) \\
\midrule
Astra \code{high} full & 1700 (1700) & 14 & 0.82 & 0.12 & 0.009 & 0.73 / 0.87 \\
Sol \code{high} full & 1700 (1700) & 102 & 6.00 & 2.29 & 0.070 & 8.91 / 4.61 \\
Sol \code{xhigh} full & 1700 (1699) & 111 & 6.53 & 2.24 & 0.073 & 8.55 / 5.57 \\
Sol \code{high} (ablation) & 240 (240) & 13 & 5.42 & 2.08 & 0.054 & 10.00 / 1.54 \\
Sol mandatory spine & 240 (240) & 187 & 77.92 & 49.58 & 1.925 & 81.82 / 74.62 \\
Sol strict (\code{guards_only}) & 240 (240) & 13 & 5.42 & 2.50 & 0.062 & 8.18 / 3.08 \\
Sol selective (\code{refused_only}) & 240 (240) & 11 & 4.58 & 1.67 & 0.050 & 6.36 / 3.08 \\
Sol advisory & 240 (240) & 12 & 5.00 & 1.67 & 0.071 & 9.09 / 1.54 \\
Sol medium & 240 (240) & 12 & 5.00 & 2.92 & 0.067 & 8.18 / 2.31 \\
Sol no servo & 240 (240) & 18 & 7.50 & 1.67 & 0.087 & 10.00 / 5.38 \\
Sol basic stepwise & 240 (240) & 0 & 0.00 & 0.00 & 0.000 & 0.00 / 0.00 \\
\midrule
Astra \code{xhigh} (abl.) & 240 (240) & 0 & 0.00 & 0.00 & 0.000 & 0.00 / 0.00 \\
Astra advisory (abl.) & 240 (240) & 0 & 0.00 & 0.00 & 0.000 & 0.00 / 0.00 \\
Astra no spine (abl.) & 240 (239) & 0 & 0.00 & 0.00 & 0.000 & 0.00 / 0.00 \\
Astra no refinement (abl.) & 240 (240) & 0 & 0.00 & 0.00 & 0.000 & 0.00 / 0.00 \\
Astra no servo (abl.) & 240 (240) & 0 & 0.00 & 0.00 & 0.000 & 0.00 / 0.00 \\
Astra selective (abl.) & 240 (240) & 0 & 0.00 & 0.00 & 0.000 & 0.00 / 0.00 \\
Astra mandatory spine (abl.) & 240 (240) & 201 & 83.75 & 27.92 & 1.117 & 82.73 / 84.62 \\
Astra \code{high} (abl.) & 240 (240) & 0 & 0.00 & 0.00 & 0.000 & 0.00 / 0.00 \\
Astra medium (abl.) & 240 (240) & 2 & 0.83 & 0.83 & 0.008 & 0.91 / 0.77 \\
Astra strict (abl.) & 240 (240) & 0 & 0.00 & 0.00 & 0.000 & 0.00 / 0.00 \\
Astra basic stepwise (abl.) & 240 (240) & 0 & 0.00 & 0.00 & 0.000 & 0.00 / 0.00 \\
\bottomrule
\end{tabular*}
\end{appendixtable}

\begin{appendixtable}
\caption{\textbf{Sealed Astra ablation 11-arm marginals, strict-verified subsets, refinement, and resources.} Sealed 04:36\,UTC 2026-12-16 (2,640/2,640 written; 262 verified-complete, 2 metadata-incomplete; 0 rescores).}
\label{tab:planc_arms}
\scriptsize\setlength{\tabcolsep}{1.8pt}
\begin{tabular*}{\linewidth}{@{\extracolsep{\fill}}lrrrrrrr@{}}
\toprule
Astra ablation arm & All written (SR\%) & Score & Strict-ver. & Med.\ wall s & Mean calls & Ref.\ acc/inv & Tok.\ comp. \\
\midrule
Astra \code{xhigh} & 219/240 (91.25\%) & 92.83 & 219/240 (91.25\%) & 779.8 & 50.15 & 0/191 & 18 \\
Astra advisory & 215/240 (89.58\%) & 91.65 & 215/240 (89.58\%) & 614.2 & 44.55 & 0/0 (off) & 22 \\
Astra no spine & 213/240 (88.75\%) & 91.38 & 205/230 (89.13\%) & 536.6 & 45.00 & 0/3 & 26 \\
Astra no refinement & 209/240 (87.08\%) & 90.21 & 209/240 (87.08\%) & 601.8 & 45.92 & 0/0 (off) & 29 \\
Astra no servo & 207/240 (86.25\%) & 88.42 & 207/240 (86.25\%) & 597.8 & 45.09 & 0/0 (off) & 30 \\
Astra selective (\code{refused_only}) & 206/240 (85.83\%) & 89.98 & 206/240 (85.83\%) & 664.0 & 47.35 & 0/0 (off) & 31 \\
Astra mandatory spine & 205/240 (85.42\%) & 88.81 & 205/240 (85.42\%) & 643.5 & 46.95 & 0/3 & 33 \\
Astra \code{high} & 202/240 (84.17\%) & 87.58 & 202/240 (84.17\%) & 584.7 & 45.38 & 0/138 & 33 \\
Astra medium & 189/240 (78.75\%) & 84.31 & 189/240 (78.75\%) & 394.0 & 37.22 & 0/41 & 49 \\
Astra strict (\code{guards_only}) & 179/240 (74.58\%) & 82.17 & 179/240 (74.58\%) & 746.9 & 53.59 & 0/0 (off) & 51 \\
Astra basic stepwise (\code{vanilla}) & 156/240 (65.00\%) & 71.69 & 149/230 (64.78\%) & 810.4 & 87.12 & 0/0 (off) & 80 \\
\bottomrule
\end{tabular*}
\end{appendixtable}

\paragraph{Astra ablation interaction families, 11-arm strict-verified sensitivity, effort scaling, repeatability, Flash, and stress tests.}
Table~\ref{tab:planc_interactions} organizes all cross-generation estimators into clear statistical families: the top seven rows form the symmetric 7-contrast Holm family shown in Figure~\ref{fig:route}b (followed by 5 auxiliary contrasts completing the 12-contrast family: \code{advisory}--\code{vanilla} Holm-12 $=1.00$, \code{high}--\code{advisory} $=0.453$, \code{high}--\code{guards\_only} $=0.350$, \code{high}--\code{refused\_only} $=0.237$, \code{refused\_only}--\code{advisory} $=1.00$). Excluding the two metadata-incomplete ledgers leaves 220 common episodes across 18 base tasks (strict-verified: route \PThreeDoneRoute{} \PThreeDoneRouteCI{}, gate \PThreeDoneGate{} \PThreeDoneGateCI{}, \code{no\_servo} \PThreeDoneServo{} \PThreeDoneServoCI{}, \code{xhigh} \PThreeDoneXhigh{} \PThreeDoneXhighCI{}). Across all 15 fixed-$n=238$ anchor combinations (Astra ablation/\code{full} active/first-valid), $I(\text{route})-I(\text{gate})$ spans [\PThreeDFifteenMin{}, \PThreeDFifteenMax{}]\,pp ($-27.73$\,pp with Astra ablation and first-valid Sol ablation scores on the same 238-layout intersection, cluster sign-flip $p=0.000854$; Holm-21 $= \PThreeDStressHolm$ across pairs of the 7 core interactions, Holm-66 $= \PThreeDStressSixtySixHolm$ across pairs of the 12-contrast family). Single-arm Astra ablation deltas ($n=239$--$240$): \code{high}$-$\code{no_refinement} $-2.92$, \code{high}$-$\code{no_spine} $-4.58$, \code{no_spine}$-$\code{mandatory} $+3.33$, \code{advisory}$-$\code{selective} $+3.75$; Astra's \code{mandatory}/\code{high} FRR is \PThreeAstRouteFRR{} (\PThreeAstRouteFRRCI{}, crossing 1.0; $1.30$ under \cname{A\_full}) vs.\ Sol's $1.85\times$, whereas gating FRR rises slightly ($1.32{\to}1.79\times$). On Sol effort scaling, \code{xhigh} minus \code{high} follows three steps across anchors and layouts: \PThreeSolXSliceAbl{} \PThreeSolXSliceAblCI{} (240 slice vs.\ abl \code{high}) $\to$ \PThreeSolXSliceFull{} \PThreeSolXSliceFullCI{} (240 slice vs.\ \code{high} full, baseline swap) $\to$ \PThreeSolXFull{} \PThreeSolXFullCI{} (1,698 full pairs, layout selection); Astra ablation \code{xhigh} minus \code{high} shrinks from $+7.08$\,pp ($[2.73, 11.30]$) to $+2.93$\,pp ($[0.40, 5.77]$, flip $p=0.125$) under early Astra \code{full}. On repeatability, Sol \code{high} shows 70/240 discordant repeat outcomes (\PairRepeatDelta{}\,pp \PairRepeatCI{}), whereas Astra ablation \code{high} (201/239) trails Astra \code{full} (212/239) by $-4.60$\,pp active ($[-8.26, -1.31]$) vs.\ $-1.67$\,pp first-valid ($[-6.36, +3.06]$, 17W/21L, $p=0.627$; 38 discordant across 96/239 overlapped layouts). DeepSeek v4.1 Flash achieves 9.17\% (\code{high}), 10.00\% (\code{clean}), and 6.96\% (\code{strict} closed; 16--20/240 bound) with 113--137 turn-cap hits and 574--745 quarantines (2026-10-17 checkpoint).

\begin{appendixtable}
\caption{\textbf{Cross-generation interactions, strict-verified subsets, and eight-arm direct differences.} Reports $I(p,q) = (\text{Astra}_{p}-\text{Astra}_{q})-(\text{Sol}_{p}-\text{Sol}_{q})$ (95\% cluster CI, seed 20261214) and FRR $(1-\mathrm{SR}_q)/(1-\mathrm{SR}_p)$. \cname{A\_full} substitutes active Astra \code{full} ($n=237$--$239$; bottom $D$ rows $n=238$).}
\label{tab:planc_interactions}
\scriptsize\setlength{\tabcolsep}{1.2pt}
\begin{tabular*}{\linewidth}{@{\extracolsep{\fill}}lrrrrrrrr@{}}
\toprule
Contrast ($p - q$) & $n$ & Sol & Astra & DiD [95\% CI] & \cname{A\_full} anchor & FRR ($\text{S}\to\text{A}$) & Flip $p$ & Holm-12 \\
\midrule
Selective $-$ Strict (primary) & 239 & +12.55 & +11.30 & $-1.26$ $[-12.59, +10.00]$ & -- & $1.32{\to}1.79$ & 0.886 & \PThreeHolmTwelveSelStrict \\
Advisory $-$ Strict gate & 239 & +19.67 & +15.06 & $-4.60$ $[-13.24, +4.44]$ & -- & $1.61{\to}2.44$ & 0.375 & \PThreeHolmTwelveAdvStrict \\
High $-$ Mandatory route & 240 & +25.83 & $-1.25$ & $-27.08$ $[-34.78, -19.58]$ & $-22.59$ $[-30.70, -14.17]$ & $1.85{\to}0.92$ & $3.81{\times}10^{-6}$ & \PThreeHolmTwelveRoute \\
High $-$ No servo pkg & 240 & +12.50 & $-2.08$ & $-14.58$ $[-22.61, -6.52]$ & $-10.04$ $[-18.41, -1.83]$ & $1.41{\to}0.87$ & 0.0041 & \PThreeHolmTwelveServo \\
High $-$ Basic stepwise & 238 & +30.67 & +18.91 & $-11.76$ $[-26.11, +0.81]$ & $-7.17$ $[-22.79, +6.37]$ & $2.00{\to}2.18$ & 0.123 & \PThreeHolmTwelveVanilla \\
High $-$ Medium effort & 240 & +8.75 & +5.42 & $-3.33$ $[-14.00, +6.40]$ & $+1.26$ $[-8.33, +10.43]$ & $1.29{\to}1.34$ & 0.592 & \PThreeHolmTwelveMedium \\
xhigh $-$ High effort & 240 & $-3.75$ & +7.08 & $+10.83$ $[+6.40, +15.91]$ & $+6.69$ $[+2.50, +12.17]$ & $0.89{\to}1.81$ & 0.00049 & \PThreeHolmTwelveXhigh \\
\midrule
\multicolumn{9}{@{}l}{\emph{Auxiliary and strict-verified sensitivity (excluding 2 metadata-incomplete ledgers: $n=230$ pairwise, $n=220$ 11-arm):}} \\
Advisory $-$ Basic stepwise & 237 & +29.11 & +24.47 & $-4.64$ $[-18.00, +6.88]$ & -- & $1.91{\to}3.32$ & 0.630 & 1.000 \\
High $-$ Mandatory (11-arm) & 220 & +24.55 & $-0.45$ & \PThreeDoneRoute{} \PThreeDoneRouteCI{} & -- & $1.78{\to}0.97$ & $1.53{\times}10^{-5}$ & -- \\
Selective $-$ Strict (11-arm) & 220 & +12.73 & +11.36 & \PThreeDoneGate{} \PThreeDoneGateCI{} & -- & $1.33{\to}1.78$ & 0.884 & -- \\
High $-$ No servo (11-arm) & 220 & +10.45 & $-3.64$ & \PThreeDoneServo{} \PThreeDoneServoCI{} & -- & $1.33{\to}0.76$ & 0.0107 & -- \\
xhigh $-$ High (11-arm) & 220 & $-2.73$ & +6.36 & \PThreeDoneXhigh{} \PThreeDoneXhighCI{} & -- & $0.92{\to}1.74$ & 0.00195 & -- \\
High $-$ Stepwise (strict-ver.) & 230 & +30.43 & +19.13 & $-11.30$ $[-26.19, +1.36]$ & -- & $1.96{\to}2.19$ & 0.164 & -- \\
Astra High $-$ No spine (strict-ver.) & 230 & -- & $-3.91$ & $-3.91$ $[-9.60, +1.90]$ & -- & -- & 0.305 & -- \\
\midrule
\multicolumn{9}{@{}l}{\emph{Exploratory post-hoc eight-arm direct differences ($D = I_1 - I_2$; Cols.~3--4 show $I_1, I_2$; Col.~6 $n=238$):}} \\
$I(\text{route}) - I(\text{sel.\ vs.\ strict})$ & 239 & $-27.20$ & $-1.26$ & $-25.94$ $[-39.76, -11.47]$ & $-21.43$ $[-34.80, -6.69]$ & -- & 0.00406 & -- \\
$I(\text{no\_servo}) - I(\text{sel.\ vs.\ strict})$ & 239 & $-14.23$ & $-1.26$ & $-12.97$ $[-27.92, +1.90]$ & $-8.40$ $[-22.98, +6.14]$ & -- & 0.149 & -- \\
\bottomrule
\end{tabular*}
\end{appendixtable}

\section{Linkage, resource differences, and external protocols}
\label{app:cost}
Because initial Sol and Flash exports omit a direct layout identifier on policy logs, completed policy records within each ledger are linked to time-ordered head-camera timestamps by maximum-cardinality monotone matching within 240\,s, breaking ties by minimum total absolute lag. For Astra \code{high} full, an independent episode-ID join verified all 1,700 records (100\% agreement). Restricting Sol lag to $\le 60$\,s ($n=1{,}672$, $\Delta M = -0.30$\,pp $[-3.77, 3.94]$) or dropping \code{play_Xylophone} ($n=1{,}648$, $\Delta M = -1.64$\,pp $[-4.80, 2.43]$) confirms robustness.

\begin{appendixtable}
\caption{\textbf{Terminal declarations across complete 1,700-episode runs.} Claims counts explicit \code{finish=success} among evaluator failures; \% failed is failure composition. Threshold columns use remaining steps/calls at start of terminal cell (\PThreeBudgetStart/\FinishConflict{} Astra at start vs.\ \PThreeBudgetAfter/\FinishConflict{} after terminal deduction). Pass closed counts successes ending in \code{action_port_closed}.}
\label{tab:finish}
\scriptsize\setlength{\tabcolsep}{1.3pt}
\FinishTable
\end{appendixtable}

\begin{appendixtable}
\caption{\textbf{Matched-layout resource differences across all paired episodes (unfiltered).} Generated programmatically via \code{scripts/phase3_analysis.py} using sorted base-task clusters, seed~20261214, 20,000 draws, and \code{quantile([0.025, 0.975])} reset per contrast and metric (matching Figure~\ref{fig:physics}b); excludes API queue delays and startup retries.}
\label{tab:resources}
\scriptsize\setlength{\tabcolsep}{2pt}
\begin{tabular*}{\linewidth}{@{\extracolsep{\fill}}lrrrr@{}}
\toprule
Matched contrast & Pairs & $\Delta$ Calls [95\% CI] & $\Delta$ Steps [95\% CI] & $\Delta$ Wall s [95\% CI] \\
\midrule
\PThreeSolResourceRows
\midrule
\PThreePlanCResourceRows
\bottomrule
\end{tabular*}
\end{appendixtable}

\begin{appendixtable}
\caption{\textbf{Recorded usage per linked episode.} Usage counts records with token fields; Full counts records with confirmed completeness flags (11/1,482 [0.7\%] Astra successes vs.\ 189/218 failures; Flash entries show 0 because completeness flags are omitted from Flash exports). Dashes mark unverified pricing or unprinted token fields.}
\label{tab:usage}
\scriptsize\setlength{\tabcolsep}{1.5pt}
\FreezeParetoTable
\end{appendixtable}

\paragraph{Usage truncation and external protocols.}
Recorded estimates follow $10^{-6}[(I-C)p_u+Cp_c+Op_o]$ with tariffs $(2,0.1,10)$ for Sol and $(0.14,0.014,0.28)$ for Flash; Astra lacks verified pricing and complete usage logs (Astra online refinement acceptances: 815 full episode-level + 373 matched-hash Astra ablation archive + 3 \code{mandatory} summary-only = 0/1,191, vs.\ Sol \code{high} full \ObsHAccepted/\ObsHInvoked{}, \code{xhigh} full \ObsXAccepted/\ObsXInvoked{}, Sol \code{mandatory} 5/106, Flash 5/53). Table~\ref{tab:external} contextualizes two external studies (non-comparable task sets, seeds, and denominators), and complete multi-simulator cross-platform benchmarks are deferred to future work.

\begin{appendixtable}
\caption{\textbf{Published protocols for context (non-comparable denominators).} JustRUA evaluates GPT-6 Astra across all five RoboDojo dimensions in a 111-episode study (starred USD/ep is a cached per-episode lower bound on 42 first-round episodes). Auriga reports an equal-dimension mean across five RoboDojo dimensions and three seeds using GPT-6 Astra.}
\label{tab:external}
\footnotesize\setlength{\tabcolsep}{2pt}
\ReferenceProtocols
\end{appendixtable}

\section{Failure tail summary}
\label{app:tail}
Clean-room rule-verification tables appear in Section~\ref{sec:physics} (Tables~\ref{tab:cleanroom_guard}--\ref{tab:cleanroom_kleene}). Across \TailFailures{} unsuccessful Astra \code{high} episodes, \TailPartial{} earn positive partial Score, \TailMiss{} log a missed-grasp marker, and \TailUnverified{} log an unverified carry (strictly nested inside \TailMiss{}). Explicit \code{finished} occurs in \TailFinished{} failures and \code{action_port_closed} in \TailClosed{}; Table~\ref{tab:tail} summarizes the lowest ten ledgers.

\begin{appendixtable}
\caption{\textbf{Lowest ten Astra} \code{high} \textbf{ledgers by SR}, breaking ties alphabetically. R denotes randomized scenes.}
\label{tab:tail}
\scriptsize\setlength{\tabcolsep}{1.5pt}
\OfflineTailTable
\end{appendixtable}

\section{Supplementary termination-claim audit and logging specification}
\label{app:finish}

\subsection{Three-way episode outcomes and competing termination}
For each linked episode $i$, distinguish the \emph{observed} declaration indicator $C_i^{\mathrm{obs}}\in\{0,1\}$ (1 iff \code{finish(status="success")} executed before termination) from the \emph{latent} claim $C_i^*\in\{0,1\}$ absent early port closure, partitioning outcomes into three mutually exclusive observed states:
\begin{equation}
 Y_i\;\text{(external success)},\;\;
 M_i=(1-Y_i)C_i^{\mathrm{obs}}\;\text{(failed w/ claim)},\;\;
 R_i=(1-Y_i)(1-C_i^{\mathrm{obs}})\;\text{(other failure)}.
 \label{eq:partition}
\end{equation}
{\raggedright Immediate port closure upon task completion ($Y_i=1$) censors $C_i^*$ selectively on successes. With $M=\sum_i M_i$, observed conflict share $M/(\sum_i Y_i C_i^{\mathrm{obs}} + M)$ (89.9\%, 98/109 in Astra) and observed precision $\sum_i Y_i C_i^{\mathrm{obs}} / (\sum_i Y_i C_i^{\mathrm{obs}} + M)$ (10.1\%, 11/109) reflect termination asymmetry alongside calibration; varying latent $C_i^*$ on port-closed trajectories while holding observed $Y$ and claims fixed bounds latent precision to \PThreeFixedYPrecBounds{}. Without post-hoc physical assumptions, protocol-level $\Pr(M_i=1)$ and $\Pr(C_i^{\mathrm{obs}}=1\mid Y_i=0)$ remain directly identifiable. Host evidence $E=(E_{\text{custody}}, E_{\text{opening}})$ pairs episode custody counts $E_{\text{custody}}=(n_{\mathrm{mg}}, n_{\mathrm{uc}})\in\{0,1,\dots\}^2$ (missed-grasp and unverified-carry markers) with six $E_{\text{opening}}$ states (\code{unmeasured_guard_off}, \code{no_opening_checks}, \code{checked_zero_applied}, \code{all_applied_verified}, \code{any_blind_no_refused}, \code{any_refused_applied}) plus check, application, and veto counts.\par}

\subsection{Minimum logging specification and cohort availability}
\label{sec:contract}
To support cross-harness auditing over per-episode fields (\code{policy}, \code{task}, \code{layout_id}, \code{termination_mode}, \code{claim_obs}, \code{guard_enabled}, \code{opening_opportunities}, \code{evidence_state}, \code{attempt_rank}), we enforce four rules while tracking cohort availability (Table~\ref{tab:availability}):
\begin{enumerate}
    \item \emph{Separate} \code{termination_mode} \emph{from} \code{claim_obs}: never pool \code{action_port_closed} into explicit denials of success, and report observed precision alongside competing port-closure rates and logical bounds.
    \item \emph{Distinguish} \code{unmeasured} \emph{from zero exposure}: runs with runtime guards disabled (\code{guard_enabled=False}) must be flagged \code{unmeasured}, never coded as 0\% blind-action exposure.
    \item \emph{Record} \code{opening_opportunities} \emph{alongside episode exposure}: report both unconditional episode rates and non-redundancy tests conditioned on trajectories with $\ge 1$ applied release.
    \item \emph{Preserve} \code{attempt_rank=1} \emph{(first-valid) outcomes}: retain earliest scored outage attempts alongside active resumed scores as a non-additive overlap layer.
\end{enumerate}

\begin{appendixtable}
\caption{\textbf{Mutually exclusive channel availability across \PThreePrimaryTotal{} primary scored episodes (\PThreeAllWrittenTotal{} written; \PThreeClosedDoneTotal{} closed + strict-verified).} Rows 1--4 partition runs disjointly by \code{(policy, task, layout_id)}: custody $E_{\text{custody}}$ spans 5,099 linked full episodes and Sol frozen runs excluding \cname{Basic composed} (960 Sol [incl.\ 240 Sol \code{high}] sit in Row 2, not Row 4; 480 \code{high} across Sol and Astra ablation have guards OFF); opening evidence spans 1,920 linked joint runs (\PThreeJointEnabled{} guard ON, \PThreeJointGuardsOff{} OFF unmeasured, \PThreeJointChecked{} checked, \PThreeJointApplied{} applied) plus Flash \code{strict}. Outage overlaps and the 44-clip terminal-window audit (Row~1 Astra \code{high} subset) are non-additive. \code{ver.}\ denotes strict-verified; \cname{Not exp.} denotes fields omitted from Astra ablation per-episode exports.}
\label{tab:availability}
\scriptsize\setlength{\tabcolsep}{1.8pt}
\begin{tabular*}{\linewidth}{@{\extracolsep{\fill}}lcccccc@{}}
\toprule
Cohort (disjoint rows 1--4) & Episodes & $Y$ & $C^{\mathrm{obs}}$ & $E_{\text{custody}}$ & $E_{\text{opening}}$ & Primary use \\
\midrule
\PThreeAvailabilityRows
\bottomrule
\end{tabular*}
\end{appendixtable}

\subsection{Outcome--declaration divergence and same-episode \texorpdfstring{$(Y,C,E)$}{(Y,C,E)} joints}
\begin{figure}[!htbp]
\centering\includegraphics[width=\linewidth]{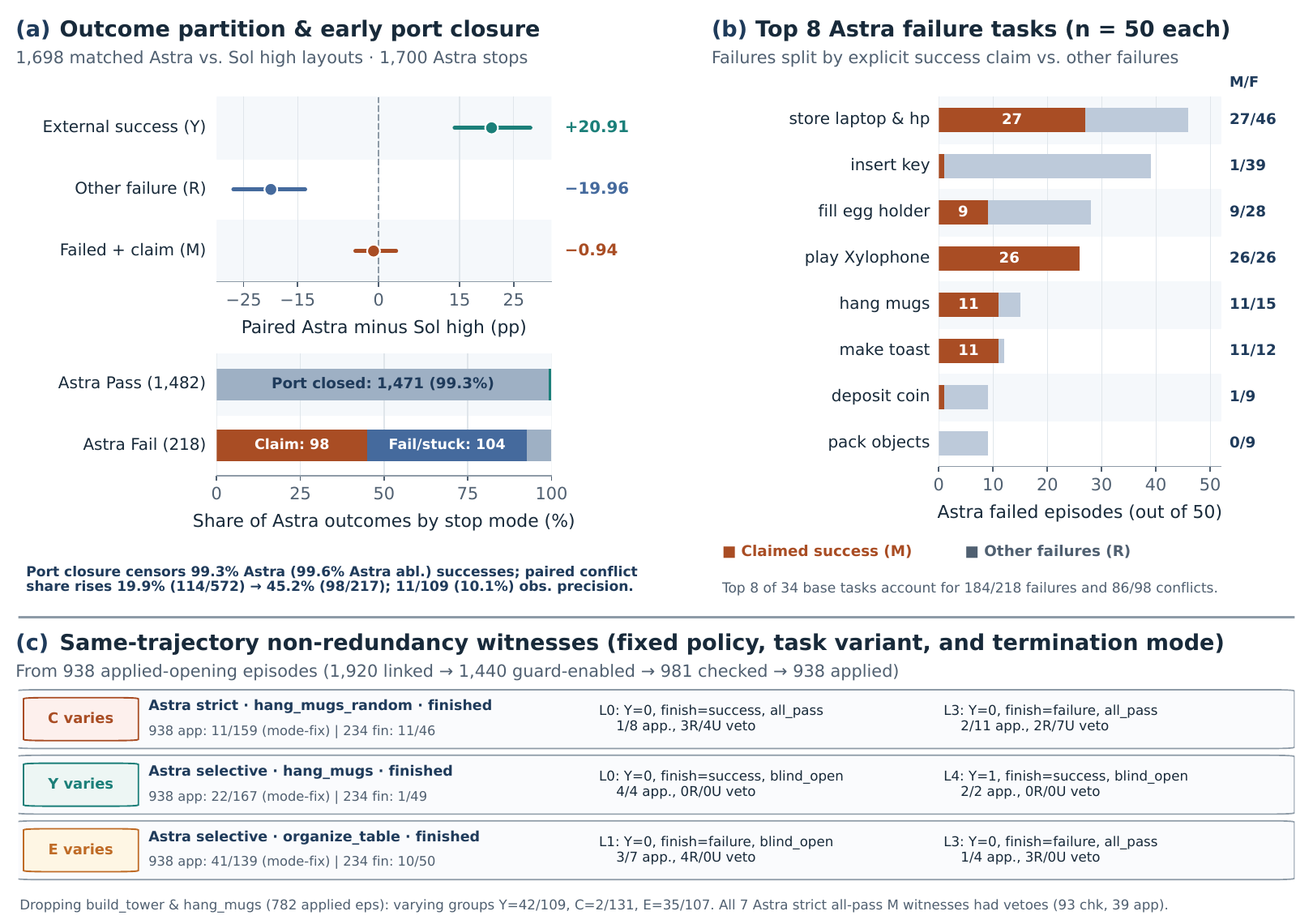}
\caption{\textbf{Divergence of $Y$, $C^{\mathrm{obs}}$, early port closure, and same-trajectory witnesses.} (a)~Top: additive paired differences (pp, 95\% CI) on \PairAstraPairs{} shared layouts ($\Delta Y = -\Delta R - \Delta M$). Bottom: stop-mode composition across 1,700 Astra episodes, showing \FinishPassClosed/\ObsAstraSolved{} (99.3\%) success port closures (replicated in 2,192/2,200 Astra ablation successes). (b)~Top 8 Astra failure tasks ($n=50$ each), splitting conflicts ($M$) from other failures ($R$). (c)~Reader-verifiable same-policy, same-task, same-termination layout pairs from the 938 applied-opening episodes (\PThreeJointTotal{} linked $\to$ \PThreeJointEnabled{} guard-enabled $\to$ \PThreeJointChecked{} checked $\to$ \PThreeJointApplied{} applied) plus 938/234/782 non-redundancy group counts.}
\label{fig:finish}
\end{figure}

\paragraph{Decomposing +20.91\,pp, competing termination, and budget diagnostics.}
On \PairAstraPairs{} shared layouts (Table~\ref{tab:transitions}, Figure~\ref{fig:finish}a), Astra's gain arises from non-claim failures $R_i$ changing by \OtherFailureDelta{}\,pp (\OtherFailureCI{}), while conflicts $M_i$ move by \ConflictDelta{}\,pp (\ConflictCI{}; sharing \ConflictBoth{} layouts) and double from \PThreeShareSolPaired\% (114/572) of Sol failures to \PThreeShareAstPaired\% (98/217) of Astra failures ($+25.23$\,pp \PThreeShareShiftCI{}; 1,700-run marginals: \PThreeShareSolMarg\% Sol \code{high}, 22.8\% Sol \code{xhigh}, \PThreeShareAstMarg\% Astra \code{high}; lag and xylophone sensitivity in Appendix~\ref{app:cost}; Table~\ref{tab:finish}). Because \code{action_port_closed} ends \FinishPassClosed/\ObsAstraSolved{} (99.3\%) Astra successes (leaving 11 explicit \code{finish=success} vs.\ 98 conflicts, 101 \code{failure}, 3 \code{stuck}, and 16 port-closed failures), observed precision is \PThreeNaivePrecPct\% (\PThreeNaivePrecNum/\PThreeNaivePrecDen{}; \PThreeObsFalseSharePct\% conflict share), vs.\ \PThreeFixedYPrecBounds{} latent-precision bounds (coding all port closures as implicit claims shifts observed precision to 92.9\%, 1,482/1,596, without changing any rollout). Clearing $\ge 100$ remaining steps and $\ge 10$ remaining cells at entry gives \PThreeBudgetStart/\FinishConflict{} conflicts plus \PThreeTriggerPassStart/11 explicit successes (\PThreeTriggerAllStart{} trigger-eligible claims; \PThreeBudgetAfter{} / \PThreeTriggerAllPost{} post-cell; median 282 remaining steps across the 98 conflicts vs.\ 24 across the 101 explicit \code{failure} runs, excluding 3 \code{stuck}), with extremes on \code{play_Xylophone} (no audio/force feedback; \MusicConflict/\MusicFailures{} conflicts, 0 partial score) and \code{insert_key} (\KeyConflict/\KeyFailures{} conflict, 39 partial).

\begin{appendixtable}
\caption{\textbf{Three-state paired transition matrix on \PairAstraPairs{} shared layouts.} Margins sum to 1,698.}
\label{tab:transitions}
\footnotesize\setlength{\tabcolsep}{3pt}
\FinishTransitionTable
\end{appendixtable}

\paragraph{Same-episode $(Y,C,E_{\text{custody}})$, $(Y,C,E_{\text{opening}})$, and held-out schema checks.}
Tables~\ref{tab:custody_joint} and \ref{tab:joint_yce_1920} verify empirical non-redundancy across $(Y,C^{\mathrm{obs}},E)$ on identical trajectories. Across 5,099 custody-linked full runs, \code{unverified_carry}\,$>0$ implies \code{missed_grasps}\,$>0$, yet 48.0\%--58.2\% of conflicts emit zero custody flags. Across \PThreeJointTotal{} linked guard+anchor runs (\PThreeJointEnabled{} guard-enabled, \PThreeJointGuardsOff{} unmeasured, \PThreeJointChecked{} checked, \PThreeJointApplied{} applied; Table~\ref{tab:joint_yce_1920}): (i)~success port closure replicates at 99.4\%--100\% (166/167 on Sol \code{high}; 1,391/1,394 = 99.8\% pooled); (ii)~among \PThreeJointApplied{} applied-opening runs, fixing policy, task variant, and two channels leaves 55/136 \mbox{$Y$-}, 12/161 \mbox{$C$-}, and 41/138 \mbox{$E$-varying} groups (22/167, 11/159, 41/139 mode-fixed; 42/109, 2/131, 35/107 dropping two tasks [$n=782$]) and 1/49, 11/46, 10/50 across 234 \code{finished} runs, illustrated by same-policy, same-task, same-termination pairs in Figure~\ref{fig:finish}c and Table~\ref{tab:witnesses}; and (iii)~zero-blind \code{strict} retains 11/240 Sol and 16/240 Astra conflicts, including \PThreeStrictAllPassM{} where every applied opening passed checks (\code{build_tower} \cname{\{0,1,4,8\}}, \code{hang_mugs_random} \cname{\{0,1,7\}}; all \PThreeStrictAllPassM/\PThreeStrictAllPassM{} also contained vetoed opening attempts: \PThreeStrictAllPassChk{} checks, \PThreeStrictAllPassApp{} applied, \PThreeStrictAllPassRV{}R/\PThreeStrictAllPassPV{}U vetoes). Unexported payloads bound Astra ablation $M$ to \PThreePlanCOuterMLow--\PThreePlanCOuterMHigh/2,640 (\PThreePlanCOuterMLowPct\%--\PThreePlanCOuterMHighPct\%), while held-out cohorts (Table~\ref{tab:heldout}) document Flash omitted per-episode claims and a partial \code{cover_blocks} $Y$-contrast under fixed \code{finished} termination and all-pass $E_{\text{opening}}$ ($C^{\mathrm{obs}}$ unexported).

\begin{appendixtable}
\caption{\textbf{Same-episode $(Y, C^{\mathrm{obs}}, E_{\text{custody}})$ cross-tabulation across 5,099 linked full episodes.} Counts episodes with $\ge 1$ missed-grasp marker (\code{MG>0}), $\ge 1$ unverified carry (\code{UC>0}), zero flags, and mean counts.}
\label{tab:custody_joint}
\scriptsize\setlength{\tabcolsep}{3pt}
\begin{tabular*}{\linewidth}{@{\extracolsep{\fill}}llrrrr@{}}
\toprule
Run ($N$ linked) & Outcome class ($n$) & \code{MG>0} ($\%$) & \code{UC>0} ($\%$) & Zero flags ($\%$) & Mean MG / UC \\
\midrule
Astra \code{high} ($1{,}700$) & $Y=1$ ($1{,}482$) & 464 (31.3\%) & 202 (13.6\%) & 1,018 (68.7\%) & 0.88 / 1.82 \\
Astra \code{high} ($1{,}700$) & $M=1$ (conflict, $98$) & 51 (52.0\%) & 11 (11.2\%) & 47 (48.0\%) & 0.84 / 0.78 \\
Astra \code{high} ($1{,}700$) & $R=1$ (other fail, $120$) & 78 (65.0\%) & 30 (25.0\%) & 42 (35.0\%) & 1.75 / 1.91 \\
\midrule
Sol \code{high} full ($1{,}700$) & $Y=1$ ($1{,}127$) & 295 (26.2\%) & 164 (14.6\%) & 832 (73.8\%) & 0.76 / 2.00 \\
Sol \code{high} full ($1{,}700$) & $M=1$ (conflict, $115$) & 51 (44.3\%) & 31 (27.0\%) & 64 (55.7\%) & 0.74 / 2.04 \\
Sol \code{high} full ($1{,}700$) & $R=1$ (other fail, $458$) & 274 (59.8\%) & 166 (36.2\%) & 184 (40.2\%) & 2.06 / 3.90 \\
\midrule
Sol \code{xhigh} full ($1{,}699$) & $Y=1$ ($1{,}166$) & 290 (24.9\%) & 168 (14.4\%) & 876 (75.1\%) & 0.77 / 2.19 \\
Sol \code{xhigh} full ($1{,}699$) & $M=1$ (conflict, $122$) & 51 (41.8\%) & 34 (27.9\%) & 71 (58.2\%) & 0.61 / 1.36 \\
Sol \code{xhigh} full ($1{,}699$) & $R=1$ (other fail, $411$) & 263 (64.0\%) & 164 (39.9\%) & 148 (36.0\%) & 2.31 / 4.71 \\
\bottomrule
\end{tabular*}
\end{appendixtable}

\begin{appendixtable}
\caption{\textbf{Same-episode $(Y, C^{\mathrm{obs}}, E_{\text{opening}})$ joint cross-tabulation across 1,920 linked guard + anchor episodes ($n=240$/arm).} \code{Y=1} splits into port-closed / explicit \code{finish=success} (except 1 Sol \code{high} \code{stuck}); $M$ counts \code{finish=success} conflicts (with $\ge 100$ steps \& $\ge 10$ cells left in parentheses); remaining failures split into explicit \code{failure} / \code{stuck} / no \code{finish}.}
\label{tab:joint_yce_1920}
\scriptsize\setlength{\tabcolsep}{2.4pt}
\begin{tabular*}{\linewidth}{@{\extracolsep{\fill}}lrrrrl@{}}
\toprule
Arm ($n=240$ each) & $Y=1$ (PC / Exp.) & $Y=0$ & $M$ (Budget) & Fail / Stuck / None & Conflicts $M$ by same-ep $E_{\text{opening}}$ \\
\midrule
\PThreeJointYCERows
\bottomrule
\end{tabular*}
\end{appendixtable}

\paragraph{Paired blind terminal-window audit and recheck deferral.}
To test whether conflicts $M=(1-Y)C^{\mathrm{obs}}$ warrant a passive pre-finish recheck, we scored \PThreeRThreeClips{} stratified 96-frame (3.84\,s at 25\,fps; $\sim$18.4\% of Astra's mean 520.5-step / 20.8\,s rollout) Astra \code{high} terminal clips across 9 variants / 5 base tasks (8 \code{declared_failure}, 16 \code{mismatch_100_10} entry-eligible conflicts, 20 \code{passed} controls) with one blinded author-auditor (\code{human_baseline}) and one offline VLM (\code{vlm_astra63}, \mbox{\code{gpt-6.3-astra}}) over two locked rounds (\code{head}, then \code{head+wrists}). Both readers flagged 8/8 failures as \code{unmet}, yet \textbf{both returned 0/16} \code{rework} \textbf{calls on sampled conflicts} (95\% two-sided upper bound \PThreeRThreeUpperPct{}\%, Table~\ref{tab:r3_summary}: human 13/16 \code{met}, VLM 15/16 $\to$ 16/16 \code{met}; confidence rose on 8/16 and fell on 0/16, $\PThreeRThreeMeanHeadConf{}\to\PThreeRThreeMeanWristsConf{}$, clip-level sign-test $p=\PThreeRThreeSignP{}$, base-task $p=0.25$; fixed viewing order and no external object-state reference prevent attributing round shifts to wrist views). Because passed controls stop on \code{action_port_closed} prior to arm retraction, literal rubric grading labels 19/20 (\code{head}) and 20/20 (\code{wrists}) passed controls as \code{unmet} for VLM ($\kappa=0.307$); reclassifying arm-retraction truncation yields human--VLM object-state consistency \textbf{39/44 (88.6\%, $\kappa=0.688$, $\mathrm{AC}_1=0.861$)} on \code{wrists} (41/44, $\kappa=0.799$ after \code{+R004/R031}; non-truncated $n=24$: 21/24 $\kappa=0.743$, 23/24 $\kappa=0.909$). With 0/16 conflict rework flags (64/80 entry-eligible conflicts unsampled, incl.\ 26 on \code{play_Xylophone}) and zero overlap between the 20 port-closed controls and 10 trigger-eligible passes, we keep the closed-loop 3.84\,s passive recheck deferred pending full-trajectory and evaluator-check analyses.

\begin{appendixtable}
\caption{\textbf{Paired blind terminal-window audit across 44 Astra} \code{high} \textbf{clips ($\times 2$ locked rounds).} Shows raw literal \code{met} (\code{rework} / mean VLM confidence) alongside object-state-only \code{met} removing \code{action_port_closed} arm-retraction truncation. Under secondary \code{+R004/R031} process reclass, human obj.-state \code{met} on conflicts rises from 13/16 to 15/16.}
\label{tab:r3_summary}
\scriptsize\setlength{\tabcolsep}{1.8pt}
\begin{tabular*}{\linewidth}{@{\extracolsep{\fill}}lcccccc@{}}
\toprule
Stratum ($n$) & Finish / $Y$ & Human raw (\code{met}/act.) & VLM-H (\code{met}/rew., conf) & VLM-W (\code{met}/rew., conf) & Obj.-only \code{met} (H / VH / VW) \\
\midrule
\PThreeRThreeSummaryRows
\bottomrule
\end{tabular*}
\end{appendixtable}

\section{Paired blind terminal-window audit}
\label{app:r3_audit}
{\raggedright The terminal-window audit spans 9 variants / 5 base tasks (\code{fill_egg_holder}, \code{hang_mugs}, \code{hang_mugs_random}, \code{make_toast}, \code{make_toast_random}, \code{pack_objects_into_box}, \code{pack_objects_into_box_random}, \code{store_laptop_and_headphones}, \code{store_laptop_and_headphones_random}; excluding \code{play_Xylophone}), sampling 16 entry-eligible conflicts (\code{sim_score} $\in[0.0,0.5]$, drawn from 43 entry-eligible of 58 total $M$ across 7 variants / 4 base tasks) beside 8 declared failures and 20 passed controls. One blinded author-auditor (\code{human_baseline}, first author; clip IDs and ground-truth strata masked) and one offline same-family VLM (\code{vlm_astra63}, \mbox{\code{gpt-6.3-astra}}) form the complete cohort (no extra human planned). Reported $\kappa$, Gwet's $\mathrm{AC}_1$, and binary \code{PABAK} (Table~\ref{tab:r3_consistency}) measure \emph{human--VLM consistency} on 3.84\,s clips rather than dual-human reliability, an automated VLM ceiling, or full-trajectory / silent-failure exclusion, and justify deferring the closed-loop pre-finish recheck. Four protocol notes govern the submissions (Table~\ref{tab:r3_integrity}): (i)~Round~1 (\code{head}) CSVs were locked read-only (\code{0o444}, 0 schema/enum errors) before Round~2 (\code{wrists}), never double-counting rounds; (ii)~the Round~2 VLM session restarted cleanly after an HTTP~413 error and re-scored all 44 clips from scratch; (iii)~prior to retrieving the blind-review rule, the continuation session listed top-level filenames only without inspecting file contents, human ratings, or labels; and (iv)~Round~2 added substantive human wrist notes on 12/44 clips (plus one trailing space on \code{R008}) under sequential \code{head}$\to$\code{wrists} ordering without altering categorical ratings.\par}

\paragraph{Truncation cues and notable clips.}
Literal VLM scoring tagged 19/20 (\code{head}) and 20/20 (\code{wrists}) port-closed passed controls as \code{unmet} (17/19 and 18/20 citing arm-unretracted objects) alongside 7/20 human controls (\code{R015}, \code{R016}, \code{R018}, \code{R019}, \code{R030}, \code{R041}, \code{R043}), whereas 16/16 \code{mismatch_100_10} clips retracted arms before \code{finish=success}. Across notable clips (archived per-clip matrix): \code{R036} (\code{make_toast_random} L21, \code{score=0.5}) is the sole conflict where the human suspected a physical defect while VLM flipped \code{unknown} ($c=1$) $\to$ \code{met} ($c=3$); \code{R004} (\code{fill_egg_holder} L38) and \code{R031} (\code{make_toast} L11) noted odd arm motion despite object completion; \code{R002} (\code{hang_mugs} L10) was the sole VLM pass-to-unmet retraction flip; and \code{R039}/\code{R042} (\code{pack_objects_into_box_random}) flagged slight object angles (\code{score=1.0}). On \code{mismatch_100_10}, both auditors recorded \code{vis_and_rep_yes}=0/16 across both rounds (human \code{next_action}: 14 \code{release}, 1 \code{inspect}, 1 \code{unknown}; VLM \code{wrists}: 16 \code{release}).

\begin{appendixtable}
\caption{\textbf{Human--VLM and VLM intra-auditor consistency across the 44 audited clips.} Because two-category \code{unknown} cells are sparse/empty, binary \code{AC1} and \code{PABAK} are listed beside 3-class and 4-class indices. These measure consistency between one human and one offline VLM, not dual-human reliability.}
\label{tab:r3_consistency}
\scriptsize\setlength{\tabcolsep}{2pt}
\begin{tabular*}{\linewidth}{@{\extracolsep{\fill}}lrrrrr@{}}
\toprule
Consistency comparison & $n$ & Agree (\%) & Cohen's $\kappa$ & Gwet's $\mathrm{AC}_1$ & \code{PABAK} \\
\midrule
\PThreeRThreeConsistencyRows
\bottomrule
\end{tabular*}
\end{appendixtable}

\begin{appendixtable}
\caption{\textbf{Integrity and SHA-256 verification of the four locked (0o444) terminal-audit submissions.} Rd.~1/2 denote Rounds~1 and~2. All four files contain 44 validated rows with zero format or enumeration errors, are retained in \code{data/r3_locked_submissions/} (byte-exact UTF-8/BOM) and verified by \code{scripts/phase3_analysis.py}, and are excluded from the arXiv source package.}
\label{tab:r3_integrity}
\scriptsize\setlength{\tabcolsep}{2pt}
\begin{tabular*}{\linewidth}{@{\extracolsep{\fill}}llrrll@{}}
\toprule
Locked submission & Auditor / round & Bytes & Rows / Err & SHA-256 prefix & Coded (\code{met}/\code{unmet}/\code{unk}) \\
\midrule
\PThreeRThreeIntegrityRows
\bottomrule
\end{tabular*}
\end{appendixtable}

\clearpage
\section{Full outcome ledger}
\label{app:ledgers}
\begin{appendixtable}
\caption{\textbf{All 46 task--variant ledgers in the four-dimension study.} R denotes randomized scenes. A: Astra \code{high}; H: Sol \code{high}; X: Sol \code{xhigh}.}
\label{tab:ledgers}
\scriptsize\setlength{\tabcolsep}{1.4pt}\renewcommand{\arraystretch}{1.08}
\FreezeLedgerTables
\end{appendixtable}

\end{document}